\documentclass{article} 
\usepackage[OT1]{fontenc}
\usepackage{iclr2027_conference,times}
\ifdefined\XeTeXversion
  \usepackage{newunicodechar}
  \newunicodechar{ñ}{\~n}
  \newunicodechar{ó}{\'o}
  \newunicodechar{é}{\'e}
  \newunicodechar{í}{\'i}
  \newunicodechar{ü}{\"u}
  \newunicodechar{ø}{\o}
  \newunicodechar{–}{--}
\fi

\usepackage{amsmath,amsfonts,bm}

\def\eqref#1{equation~\ref{#1}}

\def\1{\bm{1}}

\DeclareMathAlphabet{\mathsfit}{\encodingdefault}{\sfdefault}{m}{sl}
\SetMathAlphabet{\mathsfit}{bold}{\encodingdefault}{\sfdefault}{bx}{n}

\DeclareMathOperator*{\argmax}{arg\,max}

\usepackage{xcolor}
\definecolor{paperlink}{RGB}{0,70,140}
\usepackage[
  colorlinks=true,
  linkcolor=paperlink,
  citecolor=paperlink,
  urlcolor=paperlink
]{hyperref}
\usepackage{url}
\usepackage{booktabs}
\usepackage{graphicx}

\newcommand{\paperfigref}[1]{\hyperlink{figtop:#1}{Figure~\ref*{#1}}}
\newcommand{\paperfiganchor}[1]{\hypertarget{figtop:#1}{}}
\newcommand{\papertabref}[1]{\hyperref[#1]{Table~\ref*{#1}}}
\newcommand{\paperappref}[1]{\hyperref[#1]{Appendix~\ref*{#1}}}
\newcommand{\papersectionref}[1]{\hyperref[#1]{Section~\ref*{#1}}}
\newcommand{\papershortsectionref}[1]{\hyperref[#1]{\S\ref*{#1}}}
\newcommand{\paperequationref}[1]{\hyperref[#1]{equation~\ref*{#1}}}

\title{AdaWrite: Adaptive Write Depth Routing for Test-Time Training}
\author{%
\begin{minipage}[t]{\dimexpr\textwidth-2\tabcolsep\relax}
\centering
Yuan Zhuang$^{1,2,*,\dagger}$\qquad
Robert P.~Trevino$^{1}$\qquad
Dan Klarman$^{1}$\\[2pt]
Dongjin Song$^{2}$\qquad
Fei Miao$^{3}$\qquad
Xiaodong Liu$^{1,\dagger}$\\[6pt]
{\normalfont
$^{1}$Microsoft\qquad
$^{2}$University of Connecticut\qquad
$^{3}$Zhejiang University}\\[6pt]
{\normalfont\small\ttfamily
$\{$rotrevino,danklarman,xiaodl$\}$@microsoft.com\\
$\{$yuan.2.zhuang,dongjin.song$\}$@uconn.edu\quad feimiao@zju.edu.cn}
\end{minipage}%
}
\hypersetup{
  pdftitle={AdaWrite: Adaptive Write Depth Routing for Test-Time Training},
  pdfauthor={Yuan Zhuang, Robert P. Trevino, Dan Klarman, Dongjin Song, Fei Miao, Xiaodong Liu}
}

\iclrfinalcopy
\begin{document}

\maketitle
\begingroup
\renewcommand{\thefootnote}{\fnsymbol{footnote}}
\footnotetext[1]{Work done during an internship at Microsoft.}
\footnotetext[2]{Corresponding authors: Yuan Zhuang and Xiaodong Liu.}
\endgroup
\lhead{Preprint}
\suppressfloats[t]

\begin{abstract}
Test-time training (TTT) models store information from long contexts by
updating fast weights during inference. Common implementations process
every chunk at full depth, even when much of the context repeats.
We introduce AdaWrite, a parameter-efficient method that reduces the
cost of context processing, or prefill. AdaWrite learns how many
layers of a frozen TTT backbone to run for each updating chunk. An early
exit skips deeper layers and leaves their fast states unchanged.
We first train intermediate readouts, then train the router with a
detached full-depth teacher and a penalty on computation. On LaCT,
AdaWrite achieves its largest measured prefill speedup on S-NIAH-1,
a retrieval task with repetitive filler. Retrieval accuracy improves
beyond the training context length but falls on shorter inputs. The
router concentrates deep writes near the needle without supervision
on its location. Replaying the learned writes at full depth preserves
nearly all of the mean retrieval gain. On other retrieval tasks and
natural text, the router uses more
layers and achieves quality close to the full-depth baseline.
Experiments on TTT-E2E show modest computational savings with a different
memory update rule.
\end{abstract}

\section{Introduction}\label{sec:intro}

Long sequences provide context for later predictions, but useful information
may be interspersed with repeated or redundant text
\citep{ainslie2023colt5fasterlongrangetransformers}.
Test-time training (TTT) carries this context in fixed-size fast weights
\citep{sun2025learninglearntesttime}.
Recent work introduces more expressive update rules
\citep{behrouz2025titans,behrouz2026its}, scalable
chunkwise computation in LaCT \citep{zhang2025test}, and end-to-end long-context
training in TTT-E2E \citep{tandon2025endtoendtesttimetraininglong}.
Both models use every stateful layer for each memory update, regardless
of how much new information a chunk contains.

AdaWrite learns where to stop processing each updating chunk in a frozen
TTT backbone. Early exits save computation and preserve the fast states
of skipped layers. We train the policy with language-model supervision
and a penalty on computation.

\begin{figure}[t]
\centering
\paperfiganchor{fig:overview}
\includegraphics[width=\textwidth]{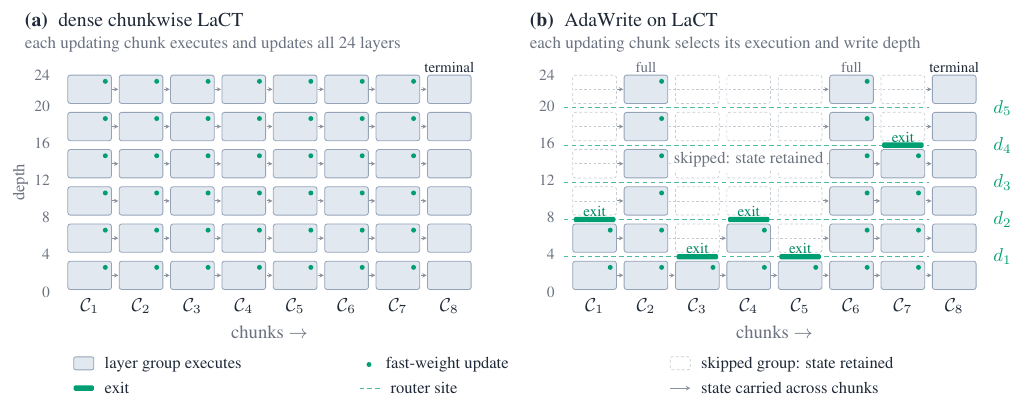}
\caption{\textbf{Adaptive write depth routing with AdaWrite.}
(a)~Dense LaCT runs all 24 layers and updates their fast weights on
chunks $\mathcal C_1$ through $\mathcal C_7$. Arrows show state flow across chunks.
(b)~AdaWrite decides whether to continue or exit at each routing site
$d_j$. An exit uses the readout at that depth and preserves each skipped
layer's incoming state ($\mathcal S_{i,\ell}=\mathcal S_{i-1,\ell}$).
In both panels, the terminal chunk $\mathcal C_8$ runs all 24 layers
without updating the fast weights.}
\label{fig:overview}
\end{figure}

Adaptive depth allocates computation for prediction
\citep{graves2017adaptivecomputationtimerecurrent,elbayad2020depthadaptivetransformer,
schuster2022confidentadaptivelanguagemodeling}. In TTT, a stopping decision
also controls the persistent memory available to later chunks
(\paperfigref{fig:overview}). Our main configurations add at most 0.2\% parameters;
forcing \textsc{Continue} everywhere
recovers the full-depth path exactly.

On RULER's single-needle retrieval task S-NIAH-1
\citep{hsieh2024rulerwhatsrealcontext}, AdaWrite speeds up LaCT prefill
by $2.24\times$ across six context lengths and improves retrieval beyond
the 64K pretraining length (\papershortsectionref{sec:experiments}).
The router learns to concentrate deep writes near the needle without task supervision.
Shuffling depths among chunks sharply reduces accuracy. Replaying the
learned writes at full depth preserves nearly all of the mean gain
(\papershortsectionref{sec:ablation}). On natural text, the default
policy keeps most layers and speeds up prefill by $1.02\times$ to
$1.06\times$. We also test AdaWrite on TTT-E2E's six stateful layers.

We make three contributions. (i)~AdaWrite jointly controls execution and
write depth for each updating chunk in a frozen TTT backbone. (ii)~We
align intermediate readouts before training the router with a gate-teacher
counterfactual (GTCF) and a survival-weighted compute loss. (iii)~On LaCT,
we demonstrate lower prefill latency and better S-NIAH-1 retrieval beyond
the training context, and separate the effects of write placement and execution depth.

\section{Related Work}\label{sec:related}

\paragraph{Test-time training and fast-weight memory.}
Test-time training began as adaptation to distribution shift
\citep{sun2020testtimetrainingselfsupervisiongeneralization,
wang2021tentfullytesttimeadaptation}. EATA selects informative test samples
to reduce adaptation cost \citep{niu2022efficienttesttimemodeladaptation}.
In sequence modeling, TTT instead uses fast weights as memory within a
context \citep{sun2025learninglearntesttime}, building on fast weight
programmers and linear attention
\citep{ba2016usingfastweightsattend,schlag2021lineartransformerssecretlyfast}.
Recent methods improve the update rule, memory architecture, or training
objective \citep{behrouz2025titans,behrouz2025atlaslearningoptimallymemorize,
zhang2025test,tandon2025endtoendtesttimetraininglong,feng2026inplacetesttimetraining}.
TNT changes memory organization and chunk size for efficient training
\citep{li2026tnt}. Gdwm allocates gradient steps across context chunks
using contextual-utility estimates
\citep{mei2026gateddifferentiableworkingmemory}.
We keep the backbone's chunk boundaries and learn where each chunk stops
in the TTT stack. Context distillation
\citep{wang2026learningremembertesttimetraining} uses a teacher to shape what
fast weights store; our teacher provides a full-depth reference for training
the exit gates (\papershortsectionref{sec:approach_gtcf}).

\paragraph{Selective and bounded memory.}
Capacity limits in linear fast-weight memories motivate selective retention
\citep{schlag2021lineartransformerssecretlyfast}. For spatial reconstruction,
Elastic TTT regularizes updates toward an anchor state to limit forgetting
\citep{ma2026fastspatialmemoryelastic}. Gated linear memories regulate
retention and writing within executed layers
\citep{yang2024gatedlinearattentiontransformers,
yang2025gateddeltanetworksimproving,hatamizadeh2026gateddeltanet2decouplingerase}.
Other approaches compress or retrieve stored activations
\citep{rae2019compressivetransformerslongrangesequence,wu2022memorizingtransformers,
zhu2025sentencekvefficientllminference,yang2026zoomrmemoryefficientreasoning};
Expire-Span learns when to discard them
\citep{sukhbaatar2021memoriescreatedequallearning}. Our policy skips
complete fast-weight transitions, preserving incoming states and saving
computation.

\paragraph{Early exit and adaptive depth.}
Early-exit systems adapt prediction depth in encoders and autoregressive
Transformers \citep{xin2020deebertdynamicearlyexiting,
elbayad2020depthadaptivetransformer,schuster2022confidentadaptivelanguagemodeling},
with intermediate readouts trained at scale in EE-LLM and LayerSkip
\citep{chen2024eellmlargescaletraininginference,Elhoushi_2024}.
Pretrained Transformers also support learned routing and layer skipping
\citep{jiang2024dllm,he2025routertuningsimpleeffectiveapproach,
laitenberger2026what}. FlexiDepth adds routers and adapters to frozen LLMs
to replace selected layer computations
\citep{luo2025adaptivelayerskippingpretrainedllms}; PuDDing selects omitted blocks from the prompt
\citep{wee2025promptbased}. These methods do not gate native TTT updates.
Stateful antecedents include Skip RNN, which learns when to preserve a
recurrent state \citep{campos2018skip}, and HM-RNN, which learns boundaries
for updating, copying, or resetting states across recurrent layers
\citep{chung2017hierarchical}. Our policy learns a stopping depth for each
native TTT chunk.

\paragraph{Conditional computation and learned routing.}
Sparse mixtures of experts route tokens across width
\citep{shazeer2017outrageouslylargeneuralnetworks}.
LD-MoLE learns token- and layer-dependent activation of LoRA experts
\citep{zhuang2026ldmole}, while HyperEdit generates request-specific low-rank
parameters for instruction-based text editing
\citep{zeng2025hypereditunlockinginstructionbasedtext}.
Mixture of depths, recursive Transformers, and CoLT5 allocate computation
across depth or branches
\citep{raposo2024mixtureofdepthsdynamicallyallocatingcompute,
bae2025mixtureofrecursionslearningdynamicrecursive,
ainslie2023colt5fasterlongrangetransformers}; and block sparse attention
selects context at chunk granularity
\citep{lu2025moba,yuan2025nativesparseattentionhardwarealigned}.
We use straight-through gradients for discrete routing
\citep{bengio2013estimatingpropagatinggradientsstochastic} and a cost penalty,
but align each decision with a complete native TTT transition. This couples
the allocation of computation to the memory available to later chunks.

\section{Approach}
\label{sec:approach}

\paperfigref{fig:overview} compares full-depth LaCT (a) with AdaWrite (b).
On each updating chunk, executed layers commit their updates and skipped
layers retain their incoming states.
After readout alignment, we train routing with a full-depth
teacher reference and a compute penalty.
\subsection{Preliminaries: Chunkwise Test-Time Training}
\label{sec:approach_preliminaries}

Let $\mathbf{x}=(x_1,\ldots,x_T)$ be split into ordered chunks
$\mathcal{C}_1,\ldots,\mathcal{C}_M$, chunk $i$ holding $n_i$ tokens. A
TTT model separates slow parameters $\theta$, fixed during inference, from
fast states at a set of stateful blocks
$\mathcal I_{\mathrm{state}}\subseteq\{0,\ldots,L-1\}$:
$\mathcal{S}_i=\{\mathcal{S}_{i,\ell}\}_{\ell\in
\mathcal I_{\mathrm{state}}}$. Each state contains fast weights and, where
present, optimizer state; attention K/V caches are handled separately. A
native chunk transition maps
$(\mathcal{C}_i,\mathcal{S}_{i-1})$ to representations $\mathbf{H}_i$ and a
new state $\mathcal{S}_i$; the current chunk is evaluated with the incoming
state before its update becomes visible. We distinguish \emph{execution
depth} $D_i$, the number of backbone blocks run on the routed path,
from \emph{write depth} $W_i$, the number of stateful blocks whose native
transition is committed.

\paragraph{The two backbones.}
We study LaCT and TTT-E2E, two chunkwise TTT backbones with public
implementations and different update mechanisms. LaCT
\citep{zhang2025test} aggregates local key--value gradients with per-token
learning rates and a stateful optimizer. TTT-E2E
\citep{tandon2025endtoendtesttimetraininglong} applies a chunk-averaged
next-token cross-entropy gradient step to fast MLPs in its deep suffix.
We preserve their update granularity, inner-loss form, optimizer, and
read-before-write schedule (\paperappref{app:backbones}); TTT-E2E evaluates
its inner gradients through the routed predictor.

\subsection{Chunk-Adaptive Write Depth Routing}
\label{sec:approach_router}
\paragraph{Sequential stopping policy.}
Following \paperfigref{fig:overview}(b), we place routers at selected layer
boundaries, called routing sites.
Index blocks from zero and let $0<d_1<\cdots<d_K<L$, with
$d_{K+1}{=}L$. Site $j$ follows the first $d_j$ blocks and controls the next
group $\mathcal G_j=[d_j,d_{j+1})$; $[0,d_1)$ is an unconditional stem.
On an eligible chunk (nonterminal, with a native update),
\textsc{Exit} predicts at the boundary and stops its stateful path, whereas
\textsc{Continue} executes $\mathcal G_j$ and advances. This is a sequential
stopping rule, not independent exit classification.

\paragraph{Why route at native update granularity.}
A native update aggregates gradients over a whole chunk, so all its tokens
share one route. Each continued group executes a complete native transition
\citep{zhang2025test,li2026tnt}. A streaming variant could choose depth
from earlier chunks alone, before seeing the current chunk. We leave this
variant for future work.

\paragraph{Router parameterization.}

At site $j$, let $h_{i,j,t}\in\mathbb R^D$ be the hidden representation of valid token $t$,
and stack these representations as
$\mathbf{H}_{i,j}=[h_{i,j,t}^{\top}]_{t=1}^{n_i}
\in\mathbb{R}^{n_i\times D}$. We take their mean and elementwise maximum,
normalize the two pooled vectors separately, and concatenate them:
\begin{align}
    \phi_{i,j}
      &=
      \left[
      N_j^{\mathrm{mean}}\!\left(
        \frac{1}{n_i}\sum_{t=1}^{n_i}h_{i,j,t}\right);
      N_j^{\mathrm{max}}\!\left(
        \max_{1\leq t\leq n_i}h_{i,j,t}\right)
      \right],\nonumber\\
    \mathbf{p}_{i,j}
      &=\operatorname{softmax}\!\left(
        A_j\phi_{i,j}+b_j\right)
        =\left(p^{\mathrm{E}}_{i,j},p^{\mathrm{C}}_{i,j}\right).
    \label{eq:router_parameterization}
\end{align}
Here $N_j^{\mathrm{mean}}$ and $N_j^{\mathrm{max}}$ are separate learned RMS
normalizers; $[\,\cdot\,;\,\cdot\,]$ denotes concatenation. Each site's
normalizers and projection $(A_j,b_j)$ are independent, with
$A_j\in\mathbb R^{2\times2D}$. The mean summarizes the chunk, while the
maximum retains strong responses at individual positions.

With a fixed route, predictions within a chunk are causal. Pooling the
whole chunk lets later tokens influence earlier predictions through the
shared route, so the routed training loss is not a strictly autoregressive
likelihood. At evaluation, the router sees only complete context chunks
and never pools held-out targets.

\paragraph{Hard execution with straight-through gradients.}
The forward pass chooses a deterministic binary action; training uses a
straight-through gradient estimator
\citep{bengio2013estimatingpropagatinggradientsstochastic}:
\begin{equation}
    \widehat{\mathbf a}_{i,j}
      =\operatorname{onehot}\!\left(
        \argmax_{c\in\{\mathrm{E},\mathrm{C}\}}p^c_{i,j}\right),
    \qquad
    \widetilde{\mathbf a}_{i,j}
      =\mathbf p_{i,j}
       +\operatorname{sg}\!\left(
         \widehat{\mathbf a}_{i,j}-\mathbf p_{i,j}\right),
    \label{eq:router_ste}
\end{equation}
Here $\operatorname{sg}$ denotes stop-gradient, so
$\widetilde{\mathbf a}_{i,j}$ has the forward value of
$\widehat{\mathbf a}_{i,j}$ and the derivative of $\mathbf p_{i,j}$.

A site is reached only if every earlier site continued. Treating the hard
topology as stop-gradient, define
\begin{equation}
    \widehat s_{i,1}=1,
    \qquad
    \widehat e_{i,j}
      =\widehat s_{i,j}\widehat a^{\mathrm{E}}_{i,j},
    \qquad
    \widehat s_{i,j+1}
      =\widehat s_{i,j}\widehat a^{\mathrm{C}}_{i,j}.
    \label{eq:hard_route}
\end{equation}
Here $\widehat s_{i,j}$ marks that chunk $i$ reaches site $j$ and
$\widehat e_{i,j}$ that its first exit occurs there; at most one
$\widehat e_{i,j}$ is nonzero, and if none is, $\widehat s_{i,K+1}{=}1$ and
the chunk reaches full depth. Hats denote hard, non-differentiated
execution variables; tildes denote hard values carrying a soft surrogate
gradient.

For an eligible chunk, the two depths are
\begin{align}
    D_i
      &=d_1+\sum_{j=1}^{K}|\mathcal G_j|\widehat s_{i,j+1},\nonumber\\
    W_i
      &=|\mathcal I_{\mathrm{state}}\cap[0,d_1)|
        +\sum_{j=1}^{K}
        |\mathcal I_{\mathrm{state}}\cap\mathcal G_j|
        \widehat s_{i,j+1}.
    \label{eq:execution_write_depth}
\end{align}
Under AdaWrite, $D_i=W_i$ on updating LaCT chunks because every block is
stateful. For TTT-E2E suffix routing,
$D_i=18+W_i$. Reported average depth means execution depth $D_i$ unless
stated otherwise.

\paragraph{Routing the persistent state.}
On an eligible chunk, each stateful layer in the stem or a continued
group commits its native update. An exit preserves these writes and
leaves each skipped layer's fast weights and optimizer state unchanged,
$\mathcal S_{i,\ell}=\mathcal S_{i-1,\ell}$ (\paperappref{app:backbones}).
The terminal prediction chunk runs at full depth without updating persistent state.

The hard variable $\widehat s_{i,j+1}$ determines whether $\mathcal G_j$
executes. For stateful layers in that group, we use
$\gamma_{i,j}=\widehat s_{i,j+1}\widetilde a^{\mathrm C}_{i,j}$ to
differentiate the state update. TTT-E2E applies this factor to the affected
inner gradients; LaCT uses it to select between incoming and candidate
fast-weight and momentum states. State-transition gradients therefore
propagate only through groups executed in the hard forward pass.

For skipped layers, we compute position-aligned K/V from the detached representation at the exit boundary.

\subsection{Exit Adapters and Two-Stage Readout Alignment}
\label{sec:approach_two_stage}

Intermediate representations need not match the input expected by the
frozen LM head. We align them using learned readouts
\citep{belrose2025elicitinglatentpredictionstransformers} and intermediate-exit
supervision \citep{chen2024eellmlargescaletraininginference,Elhoushi_2024}.
A poor shallow prediction may reflect an untrained readout rather than
insufficient depth, so we prepare the readouts before enabling routing.
Each candidate depth has a low-rank residual adapter and an independent normalization:
\begin{equation}
    R_j(h)
      =N_j^{\mathrm{exit}}\!\left(
        h+U_j\operatorname{SiLU}(V_jh)\right),
    \qquad
    V_j\in\mathbb{R}^{r\times D},
    \quad U_j\in\mathbb{R}^{D\times r}.
    \label{eq:exit_adapter}
\end{equation}
Applied tokenwise, $R_j$ produces the normalized exit representation
$\mathbf R_{i,j}=[R_j(h_{i,j,t})^{\top}]_{t=1}^{n_i}$, decoded by the
shared frozen head $W_{\mathrm{LM}}$. We set $U_j{=}0$ and copy the final
RMSNorm scale into $N_j^{\mathrm{exit}}$, initializing an identity residual
at the pretrained readout scale.

Training proceeds in two stages
(\paperfigref{fig:two_stage}, \paperappref{app:configs}).
In \emph{Stage~1}, we disable routing and train only the exit readouts on
detached boundary representations. All eligible chunks execute every layer
and commit all native updates. \emph{Stage~2} enables hard routing and
jointly trains the routers and readouts, while retaining auxiliary readout
supervision. The backbone,
final normalization, and LM head remain frozen.

\subsection{Gate-Teacher Counterfactual}
\label{sec:approach_gtcf}

An exit gate learns by comparing its selected readout with a continuation.
A continuation from the student's memory already reflects earlier routing
decisions. We therefore use a detached teacher with its own full-depth
update history to provide the gate's training reference.

Stage~2 evaluates three trajectories. The hard-policy \emph{student}
produces the predictions and maintains the committed fast states. A
\emph{continuation stream} matches it until exit, then a detached ghost
evaluates the omitted groups without committing updates. It supplies the
normalized full-depth representation $\mathbf H_i^{\mathrm{cont}}$ and the deeper probabilities used by soft
survival. A detached \emph{teacher} starts from the same initialization and
follows its own full-depth history, committing every
update. Neither auxiliary trajectory copies its states into the student.
GTCF replaces the continuation used in the selected exit gate's
straight-through derivative with the teacher representation
(\paperfigref{fig:gtcf}, \paperappref{app:backbones}).

In Stage~2, for an eligible chunk, use the stopped first-exit selector
$\widehat e_{i,j}$ from \eqref{eq:hard_route} to define
\begin{equation}
    \widehat\alpha_i
      =\sum_{j=1}^{K}\widehat e_{i,j},
    \qquad
    \widetilde\alpha_i
      =\sum_{j=1}^{K}\widehat e_{i,j}
        \widetilde a^{\mathrm E}_{i,j},
    \qquad
    \mathbf R_i^{\mathrm E}
      =\sum_{j=1}^{K}\widehat e_{i,j}\mathbf R_{i,j}.
    \label{eq:selected_exit}
\end{equation}
$\widehat\alpha_i$ records an exit, $\widetilde\alpha_i$ has the same value
but carries the selected gate's derivative, and $\mathbf R_i^{\mathrm E}$
is its readout; all are zero at full depth.

Without GTCF, the task readout is
$\widetilde\alpha_i\mathbf R_i^{\mathrm E}
 +(1-\widetilde\alpha_i)\mathbf H_i^{\mathrm{cont}}$.
GTCF substitutes the detached teacher only in the counterfactual branch whose
coefficient is zero in the hard forward pass. Let $\mathbf T_i$ be the
teacher's normalized full-depth representation and define
\begin{equation}
    \mathbf H_i^{\mathrm{cf}}
      =\widehat\alpha_i\operatorname{sg}(\mathbf T_i)
        +(1-\widehat\alpha_i)\mathbf H_i^{\mathrm{cont}},
    \qquad
    \widetilde{\mathbf H}_i
      =\widetilde\alpha_i\mathbf R_i^{\mathrm E}
        +(1-\widetilde\alpha_i)\mathbf H_i^{\mathrm{cf}} .
    \label{eq:gtcf}
\end{equation}
At an exit, $\widehat\alpha_i=\widetilde\alpha_i=1$ in value and
$\widetilde{\mathbf H}_i=\mathbf R_i^{\mathrm E}$; otherwise the ordinary
full-depth value remains. For fixed incoming student state and hard routing
decisions, the substitution preserves the current chunk's logits and
cross-entropy value. The gate comparator changes from
$\mathbf R_i^{\mathrm E}-\mathbf H_i^{\mathrm{cont}}$ to
$\mathbf R_i^{\mathrm E}-\operatorname{sg}(\mathbf T_i)$; no gradient reaches
the teacher, and the exit readout retains its LM gradient.

The teacher guides credit assignment in the spirit of counterfactual
baselines \citep{foerster2024counterfactualmultiagentpolicygradients}. Its memory may
include earlier writes the student skipped. GTCF thus provides a training
surrogate without measuring the effect of an exit on later chunks.
In TTT-E2E, routed cross-entropy also defines the inner update, so the
surrogate can affect earlier fast-weight layers through the gate's input
representations. LaCT's local key--value update is independent of this
comparator. Inference omits the teacher (\paperappref{app:e2e_inference}).

\subsection{Training Objective}
\label{sec:approach_objective}

For each sequence $b$ in minibatch $\mathcal B$, let $\mathcal M_b$ be its
nonempty set of eligible chunks. $\mathcal L_{\mathrm{LM}}$ is the next-token cross-entropy
of $\widetilde{\mathbf H}_{b,i}$, averaged over valid tokens.
$\mathcal L_{\mathrm{exit}}$ applies the same supervision at each
exit reached by the hard route, using detached boundary representations and reachability
$\widehat s_{b,i,j}$. It therefore trains only readouts, not upstream
representations or reach decisions (definitions: \paperappref{app:backbones}).

\paragraph{Efficiency loss.}
Language-model supervision does not specify a compute budget, so we penalize
continued execution using a normalized cost proxy
\citep{graves2017adaptivecomputationtimerecurrent,banino2021pondernetlearningponder}.
The stem costs $c_{\mathrm{pre}}$ and each \textsc{Continue} adds
$c_{\mathrm{grp}}$ for the next group. Stage~2 weights each site by
soft survival, the product of earlier continuation probabilities
$\rho_{b,i,j}=\prod_{k<j}p^{\mathrm C}_{b,i,k}$, with $\rho_{b,i,1}=1$.
\begin{align}
    C_{b,i}^{\mathrm{soft}}
      &=\frac{c_{\mathrm{pre}}+c_{\mathrm{grp}}
        \sum_{j=1}^{K}\rho_{b,i,j}p^{\mathrm C}_{b,i,j}}
        {c_{\mathrm{pre}}+Kc_{\mathrm{grp}}},\nonumber\\
    \mathcal{L}_{\mathrm{eff}}
      &=\frac{1}{|\mathcal{B}|}\sum_{b\in\mathcal{B}}
        \frac{1}{|\mathcal{M}_b|}
        \sum_{i\in\mathcal{M}_b}C_{b,i}^{\mathrm{soft}} .
    \label{eq:efficiency_loss}
\end{align}
Averaging within sequences gives each sequence equal weight. Stage~2
evaluates every router. At skipped sites, the ghost supplies probabilities
for the efficiency loss without changing the student's logits or committed
states. Inference omits the ghost. Our FLOP counts include the router
and readout operations used at inference (\papershortsectionref{sec:exp_flops}).

\paragraph{Router $z$-loss.}
To control router-logit growth, we use the $z$-loss $\mathcal L_z$ of
\citet{zoph2022stmoedesigningstabletransferable}, which regularizes the logits'
log-partition value (definition in \paperappref{app:backbones}).

We write the outer objective as
\begin{equation}
    \mathcal{L}
      =\mathcal{L}_{\mathrm{LM}}
       +\lambda_{\mathrm{exit}}\mathcal{L}_{\mathrm{exit}}
       +\lambda_{\mathrm{eff}}\mathcal{L}_{\mathrm{eff}}
       +\lambda_{z}\mathcal{L}_{z} .
    \label{eq:total_objective}
\end{equation}
Stage~1 optimizes only $\mathcal L_{\mathrm{exit}}$. In Stage~2,
$\mathcal L_{\mathrm{eff}}$ reaches every router through soft survival;
$\mathcal L_{\mathrm{LM}}$ trains the selected straight-through gate and
backpropagates through state operations only on the hard route. GTCF
changes the differentiation rule at the selected exit gate rather than
adding a scalar loss term; in TTT-E2E, this can also affect inner
fast-weight gradients.

\section{Experiments}\label{sec:experiments}

\subsection{Setup}\label{sec:exp_setup}

\paragraph{Models.}
We study two frozen 1B backbones with 24 layers (\paperappref{app:configs}).
For our main experiments, we pretrain LaCT from scratch on ProLong-64K
\citep{gao2025trainlongcontextlanguagemodels} at a 65{,}536-token context,
following LaCT's architecture and optimization design
\citep{zhang2025test}. For TTT-E2E we use the released checkpoint unchanged
\citep{tandon2025endtoendtesttimetraininglong}. Each baseline runs the
same checkpoint at full depth. All LaCT layers and the last six TTT-E2E
layers contain fast weights. We place five LaCT sites at depths
$\{4,8,12,16,20\}$ and three TTT-E2E sites at
$\{18,20,22\}$, with rank-128 readouts (2.0M and 1.6M trainable
parameters, approximately $0.18\%$ and $0.16\%$ of the respective
backbones). We train each routing patch on its backbone's long-context
data source (ProLong-64K for LaCT and Books3
\citep{gao2020pile800gbdatasetdiverse} for TTT-E2E) without task-specific
data. Each backbone uses one policy with $\tau=0.50$ across tasks
unless we vary the threshold in \papershortsectionref{sec:exp_guard}.

\paragraph{Evaluation.}
Only complete prefill chunks are eligible for routing. All models,
including fixed-depth controls, run the terminal chunk and all target
tokens at full depth. The terminal chunk commits no fast-weight update.
We average executed depth over eligible chunks only. Following the
small-model evaluation in LaCT \citep{zhang2025test}, we use S-NIAH-1
as our primary retrieval test.

\textbf{RULER.} The needle appears in repetitive filler (S-NIAH-1) or
essays (S-NIAH-2/3) \citep{hsieh2024rulerwhatsrealcontext}. We average accuracy
over $\{8,16,32,64,96,128\}$K tokens, with 100 examples per task and length.
Lengths beyond 64K for LaCT and 8K for TTT-E2E test extrapolation.

\textbf{LongBench~v1.} For LaCT, we use all 550 English single-document QA
examples \citep{bai2024longbenchbilingualmultitaskbenchmark} from
NarrativeQA (200), Qasper (200), and MultiFieldQA-en (150). We use the
official prompts without truncation, decode greedily for up to 128, 128,
and 64 tokens, respectively, and average answer-token F1 across the three datasets.

\textbf{LongBench~v2.} We use all 358 short and medium examples
\citep{bai2025longbenchv2deeperunderstanding}. Longer examples exceed GPU memory.
We select the answer label (A/B/C/D) with the highest summed conditional
log-likelihood and average accuracy equally over 17 subtasks.

\textbf{PG-19.} For each of 39 held-out books
\citep{rae2019compressivetransformerslongrangesequence}, we score 256
tokens after a 65{,}536-token context. By default, the last context chunk
can exit early. Its final position predicts the first continuation token.
The continuation runs at full depth as the terminal chunk. We compute
perplexity over all 9{,}984 continuation tokens.

\subsection{Main Results}\label{sec:exp_main}

\begin{figure}[t]
\centering
\paperfiganchor{fig:niah1_by_length}
\includegraphics[width=0.93\textwidth]{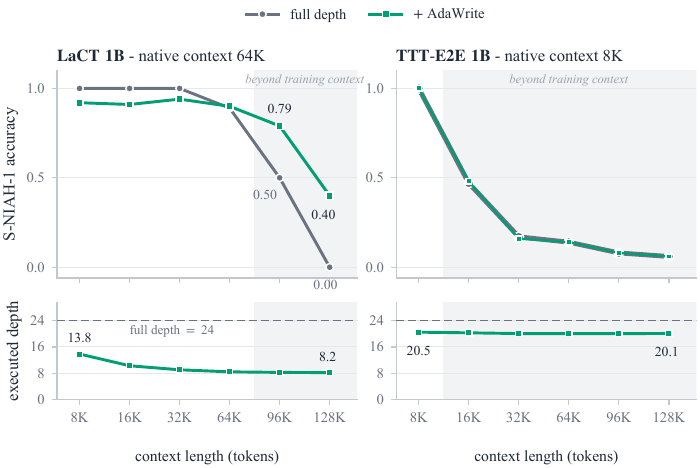}
\caption{\textbf{S-NIAH-1 accuracy and executed depth by context length}
(shading: beyond the training context; \paperappref{app:detailed}).
LaCT routing lowers accuracy through 32K, is comparable at 64K, and improves
retrieval at 96K/128K; TTT-E2E tracks its baseline.}
\label{fig:niah1_by_length}
\end{figure}

\papertabref{tab:lact_main} compares prediction quality and executed depth
for AdaWrite and each backbone's full-depth baseline.

\textbf{(1) Routing improves LaCT's S-NIAH-1 accuracy beyond 64K.}
AdaWrite executes 8.2--13.8 of 24 layers. Accuracy falls by 0.06--0.09
through 32K and is comparable at 64K (0.90 vs.\ 0.89). Beyond the
pretraining length, accuracy reaches 0.79 vs.\ 0.50 at 96K and
0.40 vs.\ 0.00 at 128K. Mean accuracy rises from 0.73 to 0.81
(\paperfigref{fig:niah1_by_length}). Both models generate answers with
the same frozen, full-depth readout.

\begin{table}[t]
\caption{Main results. S-NIAH accuracy is averaged over six lengths
(\paperappref{app:detailed}); LongBench~v2 uses macro accuracy over 17
subtasks; PG-19 pools perplexity over each book's 256-token continuation
after a 65{,}536-token context. ``D'' denotes mean executed depth over eligible prefill chunks.
TTT-E2E always executes its 18-layer prefix. Bold marks the numerically better result in each pair.}
\label{tab:lact_main}
\begin{center}
\setlength{\tabcolsep}{2.2pt}
\begin{tabular}{@{}l*{10}{c}@{}}
\toprule
& \multicolumn{2}{c}{S-NIAH-1 $\uparrow$}
& \multicolumn{2}{c}{S-NIAH-2 $\uparrow$}
& \multicolumn{2}{c}{S-NIAH-3 $\uparrow$}
& \multicolumn{2}{c}{LongBench~v2 $\uparrow$}
& \multicolumn{2}{c}{PG-19 ppl $\downarrow$}\\
\cmidrule(lr){2-3}\cmidrule(lr){4-5}\cmidrule(lr){6-7}\cmidrule(lr){8-9}
\cmidrule(lr){10-11}
Model & Acc & D & Acc & D & Acc & D & Acc & D & Ppl & D\\
\midrule
LaCT 1B (full) & 0.73 & 24.0 & 0.148 & 24.0 & 0.153 & 24.0
& 0.260 & 24.0 & \textbf{16.82} & 24.0\\
\;+ AdaWrite & \textbf{0.81} & 9.7 & \textbf{0.157} & 22.5
& \textbf{0.157} & 22.8 & \textbf{0.272} & 22.4 & 17.11 & 22.1\\
\midrule
TTT-E2E 1B (full) & 0.32 & 24.0 & \textbf{0.230} & 24.0
& \textbf{0.208} & 24.0 & \textbf{0.249} & 24.0 & \textbf{11.84} & 24.0\\
\;+ AdaWrite & 0.32 & 20.1 & 0.228 & 23.4
& 0.203 & 23.3 & 0.237 & 23.7 & 12.24 & 22.4\\
\bottomrule
\end{tabular}
\end{center}
\end{table}

\textbf{(2) One policy adapts write depth across inputs.}
At $\tau=0.50$, the LaCT router concentrates deep writes near
the needle on S-NIAH-1 (\papershortsectionref{sec:exp_needle}) and uses
22 to 23 layers on natural text and S-NIAH-2/3. Mean F1 on LongBench~v1
is 6.70\% for AdaWrite and 6.68\% for full-depth LaCT. LongBench~v2
accuracy is 0.272 vs.\ 0.260 and PG-19 perplexity is 17.11 vs.\ 16.82.
Both models struggle on S-NIAH-2/3 beyond 16K.

\begin{samepage}
\textbf{(3) The procedure also applies to TTT-E2E.}
Routing the last six layers matches full-depth S-NIAH-1 accuracy (0.32)
at a mean execution depth of 20.1 and write depth of 2.1. On PG-19,
perplexity rises from 11.84 to 12.24 while prefill FLOPs fall by a factor of $1.13$.
\paperappref{app:scope} compares suffix and whole-network routing.

\end{samepage}

\subsection{Prefill Efficiency}\label{sec:exp_flops}

\begin{figure}[t]
\centering
\paperfiganchor{fig:flops}
\includegraphics[width=0.84\textwidth]{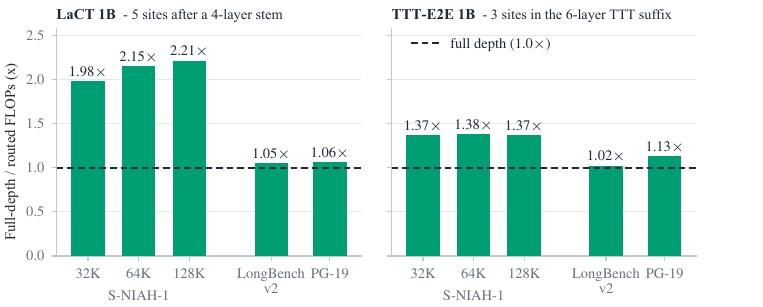}
\caption{\textbf{Analytical prefill FLOP ratio} (full depth / AdaWrite),
from observed routes. Savings are largest on S-NIAH-1 and smaller
on natural text, where routing uses more layers. Both panels include
whole-model computation. \paperappref{app:flops} reports GFLOPs per processed token.}
\label{fig:flops}
\end{figure}

We estimate prefill FLOPs from the observed routes, counting both forward
computation and fast-weight updates. \paperfigref{fig:flops} shows the ratio
of full-depth to routed FLOPs for each backbone. On S-NIAH-1 at 32K, 64K,
and 128K, the ratios range from $1.98\times$ to $2.21\times$
for LaCT and $1.37\times$ to $1.38\times$ for TTT-E2E. On LongBench~v2
and PG-19, the ratios are $1.05\times$ and $1.06\times$ for LaCT and
$1.02\times$ and $1.13\times$ for TTT-E2E.

\paragraph{Measured latency and throughput.}
We measure cached prefill on RTX 6000 Ada GPUs using LaCT in BF16 with a
batch size of one. We time the same inputs for both models and exclude
answer generation and scoring. At the default exit threshold $\tau=0.50$,
AdaWrite speeds up prefill
by $2.24\times$ across all 600 S-NIAH-1 inputs (\papertabref{tab:prefill_timing}).
Throughput rises from 28{,}089 to 62{,}858 input tokens per second.
The speedup grows from $1.30\times$ at 8K to $2.37\times$ at 128K.
Longer inputs account for more of the total prefill time and carry more
weight in the overall speedup.
\paperappref{app:flops} details the FLOP counts, timing protocol, and results by length.

\begin{table}[ht]
\caption{Cached prefill on LaCT 1B at $\tau=0.50$. Latency is the mean of
the per-input medians over six paired trials. Speedup is mean LaCT latency
divided by mean AdaWrite latency.}
\label{tab:prefill_timing}
\centering
\setlength{\tabcolsep}{3pt}
\begin{tabular*}{\linewidth}{@{\extracolsep{\fill}}lrrrrrr@{}}
\toprule
& & \multicolumn{2}{c}{Latency (ms)} & \multicolumn{2}{c}{Throughput (tokens/s)} & \\
\cmidrule(lr){3-4}\cmidrule(lr){5-6}
Workload & Inputs & LaCT & AdaWrite & LaCT & AdaWrite & Speedup \\
\midrule
S-NIAH-1     & 600 & 2,074.73 &   927.13 & 28,089 & 62,858 & $\mathbf{2.24}\times$ \\
LongBench~v1 & 550 &   489.12 &   460.48 & 29,858 & 31,716 & $\mathbf{1.06}\times$ \\
LongBench~v2 & 358 & 2,775.40 & 2,728.55 & 27,413 & 27,883 & $\mathbf{1.02}\times$ \\
PG-19        &  39 & 2,509.39 & 2,444.79 & 26,116 & 26,806 & $\mathbf{1.03}\times$ \\
\bottomrule
\end{tabular*}
\end{table}

\paragraph{Savings across tasks.}
On S-NIAH-1, AdaWrite uses 9.7 of LaCT's 24 layers on average.
Training compares the exit readout with the full-depth teacher on the
same chunk, which may favor early exits on repetitive filler.
On LongBench~v1, LongBench~v2, and PG-19, AdaWrite retains 22.1 to 22.7
layers. At $\tau=0.50$, measured prefill speedups on these tasks range
from $1.02\times$ to $1.06\times$.

\subsection{Boundary Guard and Exit Threshold}\label{sec:exp_guard}

\paragraph{Protecting the last context chunk.}
Two of the 39 PG-19 books account for the increase in perplexity at the
default threshold. In both, AdaWrite exits at layer 4 on the last context
chunk. On the other 37 books, perplexity is 16.78 for AdaWrite and 16.80
for full-depth LaCT. We therefore introduce a \emph{boundary guard} that
runs the last updating chunk at full depth in addition to the terminal
prediction chunk. Across all 39 books, the guard lowers perplexity from
17.11 to 16.80 with little change in prefill speedup ($1.026\times$ to
$1.024\times$).

\paragraph{Varying the exit threshold.}
Each routed chunk $i$ exits at the first site $j$ where $p^{\mathrm E}_{i,j}\geq\tau$.
We tune $\tau$ directly on the PG-19 and LongBench~v1 evaluation sets,
keeping the LaCT checkpoint fixed. With the guard in place, lowering
$\tau$ from 0.50 to 0.47 increases prefill speedup over full-depth LaCT
from $1.02\times$ to $1.25\times$ on PG-19 and from $1.05\times$ to
$1.19\times$ on LongBench~v1. PG-19 perplexity rises from 16.80 to 16.86
and mean QA F1 changes from 6.75\% to 6.78\%. Without the guard,
perplexity reaches 18.55 at $\tau=0.47$.
\paperappref{app:guard} reports the full sweep.

\subsection{Where the Depth Goes: Needle-Bearing Chunk Analysis}
\label{sec:exp_needle}

\begin{figure}[t]
\begin{minipage}[t]{0.485\textwidth}
\centering
\paperfiganchor{fig:needle_depth}
\includegraphics[width=\linewidth]{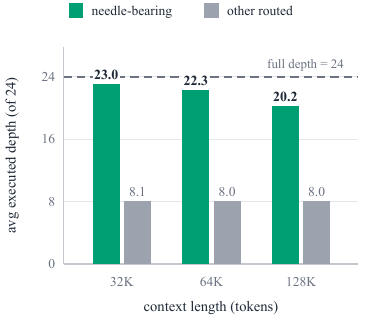}
\caption{\textbf{Where the depth goes} (AdaWrite on LaCT~1B, S-NIAH-1). Mean depth of needle-bearing and other routed chunks, excluding the unrouted terminal chunk (\paperappref{app:needle}).}
\label{fig:needle_depth}
\end{minipage}\hfill
\begin{minipage}[t]{0.485\textwidth}
\centering
\paperfiganchor{fig:ablation_scatter}
\includegraphics[width=\linewidth]{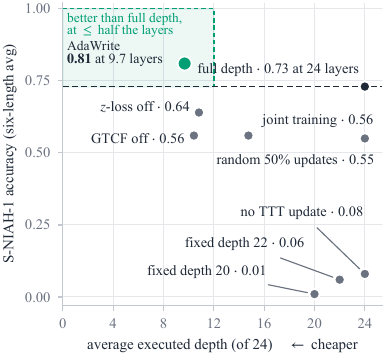}
\caption{\textbf{AdaWrite ablations} (\papertabref{tab:lact_ablation}):
S-NIAH-1 accuracy vs.\ average executed depth, LaCT~1B.}
\label{fig:ablation_scatter}
\end{minipage}
\end{figure}

The router receives no RULER or needle supervision. For analysis, we label
routed 2{,}048-token chunks that overlap the needle in 100 S-NIAH-1 prompts
at each of 32K, 64K, and 128K. These chunks average 23.0/22.3/20.2 layers,
versus 8.1/8.0/8.0 for other chunks. They make up only 6.6/3.1/1.6\% of
routed chunks but account for 92.1/97.7/95.0\% of full-depth routes.
All 14 remaining full-depth chunks immediately follow a needle-bearing chunk.
\paperappref{app:needle} gives the protocol and per-length statistics.

\section{Ablation Studies}\label{sec:ablation}

\begin{figure}[t]
\centering
\paperfiganchor{fig:ablation_by_length}
\includegraphics[width=\textwidth]{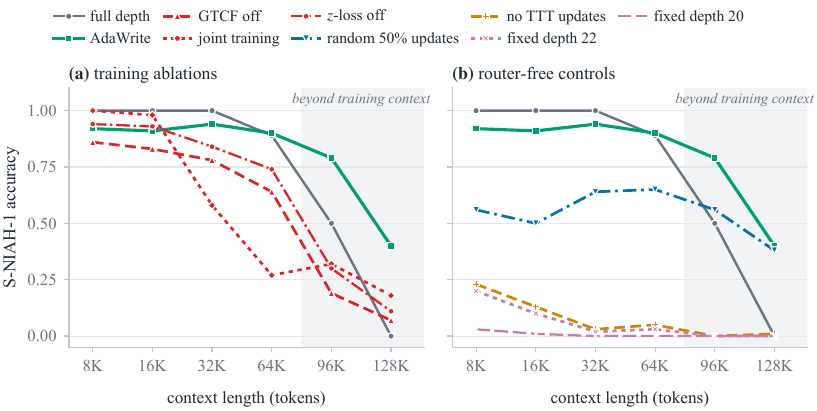}
\caption{\textbf{AdaWrite ablations by context length} (LaCT 1B, S-NIAH-1;
\papertabref{tab:app_niah1}). (a)~GTCF, readout warm-up, and the $z$-loss
help most at longer contexts. (b)~Random 50\% updates improve extrapolation
but reduce shorter-context accuracy; fixed depths and no updates perform worse.}
\label{fig:ablation_by_length}
\end{figure}

We study how training, execution depth, and the placement of fast-weight
updates affect LaCT. \paperfigref{fig:ablation_scatter} and
\paperfigref{fig:ablation_by_length} summarize the training and
router-free controls (\papertabref{tab:lact_ablation}, \paperappref{app:ablations}).

\paragraph{GTCF.}
Using the student's ghost continuation in place of the teacher lowers
S-NIAH-1 accuracy from 0.81 to 0.56 and raises mean depth from 9.7 to
10.4 layers (\paperappref{app:ablation_gtcf}).

\paragraph{Two-stage readout alignment.}
Joint training without the readout-only stage gives 0.56 accuracy at 14.8 layers,
versus 0.81 at 9.7 after readout alignment
(\paperappref{app:ablation_alignment}).

\paragraph{Router $z$-loss.}
Removing the $z$-loss lowers S-NIAH-1 accuracy to 0.64 at depth 10.8 and
raises PG-19 perplexity to 18.28 at depth 18.8
(\paperappref{app:ablation_zloss}).

\paragraph{Fixed-depth controls.}
With the same readout rank and training budget, fixed depths of 20 and 22
give S-NIAH-1 accuracies of 0.01 and 0.06 despite using more layers than
AdaWrite (\paperappref{app:ablation_fixed}).

\paragraph{Update-schedule controls.}
Without fast-weight updates, mean S-NIAH-1 accuracy falls to 0.08.
At full depth, retaining each update with probability 0.5 raises 128K
accuracy from 0.00 to 0.38 but lowers the mean from 0.73 to 0.55.
AdaWrite scores 0.40 and 0.81, respectively (\paperappref{app:ablation_updates}).
\paperappref{app:label_diagnostic} examines the controls' LongBench~v2 scores.

\paragraph{Depth shuffling.}
Random thinning changes both the number and the placement of writes.
To test whether placement matters, we shuffle AdaWrite's chosen depths among the
updating chunks of each input, preserving the number of writes at every
layer. Mean S-NIAH-1 accuracy falls from 0.810 to 0.236 across five
permutations per input (\papertabref{tab:write_placement}).

\paragraph{Write-only routing.}
We replay AdaWrite's write decisions while executing all 24 layers with
native attention K/V and fast-weight reads. Mean S-NIAH-1 accuracy is
0.807, compared with 0.810 for AdaWrite and 0.732 for full-depth LaCT.
With the same write schedule, early exit reduces analytical prefill FLOPs
at 128K from 89.6\% to 45.2\% of the full-depth cost
(\papertabref{tab:write_only}).

\section{Conclusion}\label{sec:conclusion}

AdaWrite learns a stopping depth for each updating chunk in a frozen
TTT model. On LaCT, it speeds up
prefill most on S-NIAH-1, where deep writes concentrate near the needle
and retrieval improves beyond the training context. The write-only
controls retain nearly all of this task's mean retrieval gain, while
early exit accounts for most of the reduction in prefill FLOPs.
On natural text, the default policy keeps most layers. With the boundary
guard, tuning the exit threshold on the evaluation sets yields larger
speedups with little change in PG-19 perplexity or LongBench~v1 F1. Results on
TTT-E2E extend the approach to a second memory update rule.

\subsubsection*{The Use of Large Language Models}
We used large language models to edit and polish the writing, to assist in
writing and reviewing code, to generate figures from author-provided
results, to search and summarize related literature, and to assist in
analyzing and interpreting results that the authors computed. We did not use
them for synthetic data generation, theoretical modeling or proofs,
methodology design, or as a source of experimental results. All research
ideas, experiments, and claims were designed, executed, and verified by the
authors, who take full responsibility for the content.

\subsubsection*{Acknowledgments}
We thank Zheng Zhan, Ying Fan, and Zeliang Zhang for their insights and feedback throughout our discussions. We also thank the anonymous reviewers for their constructive suggestions, which helped us strengthen the paper.

\bibliography{iclr2027_conference}
\bibliographystyle{iclr2027_conference}

\appendix
\section{Backbone Update Rules and Router Regularization}
\label{app:backbones}

For completeness, we give the native chunk transitions of the two backbones
in the notation of \papershortsectionref{sec:approach_preliminaries}, and the router
$z$-loss of \papershortsectionref{sec:approach_objective}.

\paragraph{LaCT.}
LaCT uses a fast network $f_\Omega$ as an associative memory
\citep{zhang2025test}. For one stateful layer, suppressing its layer index, let the query, key, and value projections be
$(q_t,k_t,v_t)$ and the predicted learning rates be $\eta_t$. It aggregates a local
key--value association gradient with
$\ell_{\mathrm{KV}}(f_\Omega(k),v)=-f_\Omega(k)^\top v$:
\begin{align}
    G_i
      &=\left.\nabla_\Omega\sum_{t\in\mathcal{C}_i}\eta_t\,
        \ell_{\mathrm{KV}}\!\left(f_\Omega(k_t),v_t\right)
        \right|_{\Omega=\Omega_{i-1}},\nonumber\\
    \mathcal{S}_i
      &=\operatorname{Update}(\mathcal{S}_{i-1},G_i;\mathcal{C}_i),
    &o_t&=f_{\Omega_{i-1}}(q_t),\quad t\in\mathcal{C}_i .
    \label{eq:lact_update_apply}
\end{align}
Here $\Omega_{i-1}$ is the fast-weight component of $\mathcal S_{i-1}$ and
$\operatorname{Update}$ is LaCT's native stateful optimizer, including
chunk-conditioned coefficients such as predicted momentum; the incoming
memory answers current queries before the update commits, and the inner
objective is local to each layer rather than the LM loss. An executed LaCT
layer retains this local objective, optimizer, and read-before-write
schedule; routing suppresses the updates of skipped layers.

\paragraph{TTT-E2E.}
TTT-E2E continues next-token training on the test sequence itself
\citep{tandon2025endtoendtesttimetraininglong}. Let
$\ell_t(\Omega)=\operatorname{CE}(f_{\theta}(x_{\leq t-1};\Omega),x_t)$. The
full-depth backbone's chunk update and meta-training objective are
\begin{equation}
    \Omega_i
    =\Omega_{i-1}-\frac{\eta}{n_i}
      \sum_{t\in\mathcal{C}_i}\nabla_\Omega\ell_t(\Omega_{i-1}),
    \qquad
    \mathcal{L}_{\mathrm{E2E}}(\Omega_0;\mathbf{x})
    =\frac{1}{T}\sum_{i=1}^{M}\sum_{t\in\mathcal{C}_i}
      \ell_t(\Omega_{i-1}).
    \label{eq:e2e_update_and_objective}
\end{equation}
Meta-training differentiates through these updates to learn an
initialization $\Omega_0$ whose updates improve predictions as context
accumulates; in our backbone, MLPs in a deep suffix supply the fast weights
and sliding-window attention provides token mixing. Under routing, the
cross-entropy is evaluated through the routed predictor and differentiated
with its straight-through gates; gradients are applied only to executed
fast-weight layers. During Stage~2, this differentiation includes GTCF
(\papershortsectionref{sec:approach_gtcf}). At inference, the inner update
uses the teacher-free routed predictor, retaining straight-through gate
derivatives (\paperappref{app:e2e_inference}).

\paragraph{Router $z$-loss.}
To stabilize router training, we regularize the router logits
$\mathbf z_{b,i,j}=A_j\phi_{b,i,j}+b_j$ of
\eqref{eq:router_parameterization} with a $z$-loss \citep{zoph2022stmoedesigningstabletransferable},
\begin{equation}
    \mathcal{L}_{z}
      =\frac{\displaystyle
        \sum_{b\in\mathcal B}\sum_{i\in\mathcal M_b}\sum_{j=1}^{K}
        \widehat s_{b,i,j}
        \Big(\log\!\!\sum_{c\in\{\mathrm E,\mathrm C\}}\!\!
        \exp\big(z^{c}_{b,i,j}\big)\Big)^{2}}
        {\displaystyle\max\!\left\{1,
        \sum_{b\in\mathcal B}\sum_{i\in\mathcal M_b}\sum_{j=1}^{K}
        \widehat s_{b,i,j}\right\}}.
    \label{eq:router_z_loss}
\end{equation}
Only sites reached by the stopped hard policy contribute. The penalty acts on the log-partition value of their logits.

\paragraph{Routed state transition.}
For an eligible chunk, let $\mathcal S_{i-1,\ell}$ be the persistent
state of a stateful layer $\ell\in\mathcal I_{\mathrm{state}}$ before chunk
$i$, including optimizer state when present. Let
$\mathcal S^{\mathrm{cand}}_{i,\ell}$ be the candidate state produced by the
routed update rule when that layer executes. The shared
hard-forward invariant, defined only for stateful layers, is
\begin{equation}
    \mathcal S_{i,\ell}
      =
      \begin{cases}
        \mathcal S^{\mathrm{cand}}_{i,\ell},
          &\ell\in\mathcal I_{\mathrm{state}}\cap[0,d_1),\\
        \mathcal S^{\mathrm{cand}}_{i,\ell},
          &\ell\in\mathcal I_{\mathrm{state}}\cap\mathcal G_j
           \ \text{and}\ \widehat s_{i,j+1}=1,\\
        \mathcal S_{i-1,\ell},
          &\ell\in\mathcal I_{\mathrm{state}}\cap\mathcal G_j
           \ \text{and}\ \widehat s_{i,j+1}=0.
      \end{cases}
    \label{eq:routed_state_transition}
\end{equation}

\paragraph{Language-model and exit-readout losses.}
For a minibatch $\mathcal B$, index sequences by $b$ and let $\mathcal M_b$
be the eligible chunks of sequence $b$. Let
$m_{b,i,t}\in\{0,1\}$ be the valid-token mask, $y_{b,i,t}$ the next-token
target, and $\widetilde h_{b,i,t}$ the corresponding row of
$\widetilde{\mathbf H}_{b,i}$. During Stage~1, and for
$i\notin\mathcal M_b$ in Stage~2, this representation is the ordinary
normalized full-depth output, and the hard reachability
$\widehat s_{b,i,j}$ of \paperequationref{eq:hard_route} equals one for every
site during Stage~1. With token losses
$\ell^{\mathrm{LM}}_{b,i,t}
=\operatorname{CE}(W_{\mathrm{LM}}\widetilde h_{b,i,t},y_{b,i,t})$ and
$\ell^{\mathrm{exit}}_{b,i,j,t}$ defined by
\begin{equation}
    \ell^{\mathrm{exit}}_{b,i,j,t}
      =\operatorname{CE}\!\left(
        W_{\mathrm{LM}}R_j\!\left(\operatorname{sg}(h_{b,i,j,t})\right),
        y_{b,i,t}\right),
    \label{eq:exit_token_loss}
\end{equation}
the aggregated losses are
\begin{align}
    \mathcal{L}_{\mathrm{LM}}
      &=\frac{\sum_{b\in\mathcal B}\sum_{i,t}m_{b,i,t}\,
        \ell^{\mathrm{LM}}_{b,i,t}}
        {\sum_{b\in\mathcal B}\sum_{i,t}m_{b,i,t}},\nonumber\\
    \mathcal{L}_{\mathrm{exit}}
      &=\frac{\sum_{b\in\mathcal B}\sum_{i\in\mathcal M_b}
        \sum_{j,t}\widehat s_{b,i,j}m_{b,i,t}\,
        \ell^{\mathrm{exit}}_{b,i,j,t}}
        {\sum_{b\in\mathcal B}\sum_{i\in\mathcal M_b}
         \sum_{j,t}\widehat s_{b,i,j}m_{b,i,t}} .
    \label{eq:lm_and_exit_loss}
\end{align}
In Stage~2, each readout is supervised whenever it is reachable under the
hard policy.

\begin{figure}[t]
\centering
\paperfiganchor{fig:gtcf}
\includegraphics[width=\textwidth]{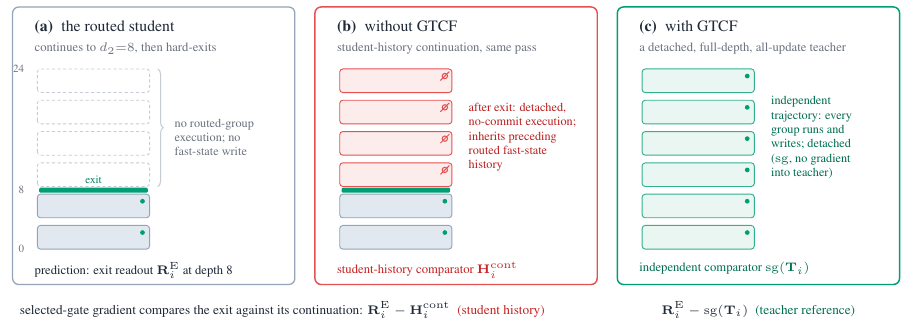}
\caption{\textbf{Gate-Teacher Counterfactual in AdaWrite.} The gate compares its
selected exit (a) with a continuation. Without GTCF~(b), the continuation
uses the student's routed fast states but commits no updates. GTCF~(c)
uses a detached teacher that follows its own full-depth state history and
commits every update. For fixed incoming student
state and hard decisions, the current chunk's logits and cross-entropy
value are preserved. No gradient flows into the teacher; in TTT-E2E, the
changed gate derivative can affect inner fast-weight updates.}
\label{fig:gtcf}
\end{figure}

\subsection{TTT-E2E inference}\label{app:e2e_inference}

Inference omits the teacher and ghost continuation. For an eligible chunk
that exits at site $j$, let $\mathbf H_i^{\mathrm E}=\mathbf H_{i,j}$ be
its boundary representation and let $N_{\mathrm{final}}$ apply the frozen
final normalization tokenwise. The teacher-free comparator and task
readout are
\begin{equation}
    \mathbf C_i^{\mathrm{infer}}
      =N_{\mathrm{final}}\!\left(
        \operatorname{sg}(\mathbf H_i^{\mathrm E})\right),
    \qquad
    \widetilde{\mathbf H}_i^{\mathrm{infer}}
      =\widetilde\alpha_i\mathbf R_i^{\mathrm E}
        +(1-\widetilde\alpha_i)\mathbf C_i^{\mathrm{infer}} .
    \label{eq:e2e_inference_readout}
\end{equation}
Here $\widetilde\alpha_i$ and $\mathbf R_i^{\mathrm E}$ are defined in
\eqref{eq:selected_exit}. A chunk that does not exit uses its ordinary
normalized full-depth output. Slow backbone parameters, routers, and
readouts remain fixed; only fast weights adapt.

For each updating chunk, inference proceeds as follows:
\begin{enumerate}
    \item Read the incoming fast weights and follow the hard route.
    After an exit, preserve skipped fast states and calculate their
    position-aligned K/V from the detached exit boundary.
    \item Decode the task readout through the frozen LM head and form
    its cross-entropy $\mathcal L_i^{\mathrm{infer}}$, averaged over
    valid tokens. Differentiate this loss with
    respect to the incoming fast weights, retaining the selected gate's
    straight-through derivative through its input representations.
    \item Mask gradients to executed fast-weight layers before
    clipping and applying the configured SGD step. With
    $\widehat w_{i,\ell}\in\{0,1\}$ indicating whether fast-weight layer
    $\ell$ executed, the update is
    \begin{equation}
        G_i
          =\left\{
            \widehat w_{i,\ell}
            \nabla_{\Omega_\ell}
              \mathcal L_i^{\mathrm{infer}}(\Omega_{i-1})
           \right\}_{\ell\in\mathcal I_{\mathrm{state}}},
        \qquad
        \Omega_i
          =\Omega_{i-1}-\eta_i\operatorname{Clip}(G_i).
        \label{eq:e2e_inference_update}
    \end{equation}
    $\operatorname{Clip}$ bounds the global gradient norm of the masked
    collection by $1.0$. During both router training and inference, the
    inner optimizer is stateless SGD with $\eta_i=1.0$ and no learning-rate
    warm-up; \papertabref{tab:app_hparams} specifies the separate outer optimizer.
    Current predictions use
    $\Omega_{i-1}$, and $\Omega_i$ becomes available to later chunks.
\end{enumerate}

At an exit, $\widetilde\alpha_i=1$ in value. For fixed incoming student
state and hard decisions, replacing the training-time teacher comparator
therefore preserves the current chunk's logits and cross-entropy value.
The change in the gate derivative can alter the inner update and later
routing decisions. All reported TTT-E2E results use this teacher-free
inference rule. Terminal chunks run at full depth without updating
fast weights; answer processing follows the full-depth protocol in
\papershortsectionref{sec:exp_setup}.

\section{Training Configurations}\label{app:configs}

\begin{figure}[t]
\centering
\paperfiganchor{fig:two_stage}
\includegraphics[width=\textwidth]{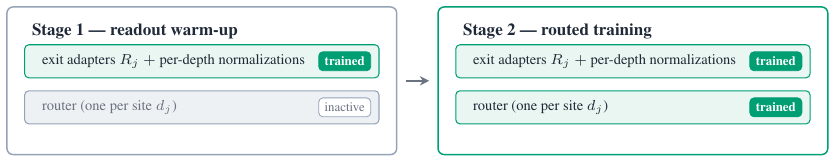}
\caption{\textbf{Two-stage training for AdaWrite.} The backbone, final normalization,
and LM head are frozen throughout. Stage~1 trains only the exit readouts,
with all layers executed and all native updates enabled. Stage~2 enables
hard routing and trains the router and readouts jointly.}
\label{fig:two_stage}
\end{figure}

\paragraph{Backbones.}
Routing preserves each backbone's update granularity, inner-loss form,
optimizer, and read-before-write schedule; \paperappref{app:backbones}
describes the routed TTT-E2E gradient.
Our LaCT backbone follows LaCT's architecture and fast-weight optimization
design \citep{zhang2025test}: 24 layers, hidden size 1{,}536, 24 attention
heads, four SwiGLU fast-weight heads, rank-32 learnable initial fast
weights, per-token learning rates, momentum, Muon, and a 2{,}048-token
chunk/window. We independently pretrain this 1.093B checkpoint, referred to
as LaCT~1B throughout, from random initialization on ProLong-64K \citep{gao2025trainlongcontextlanguagemodels}
at 65{,}536-token context, using the Llama-3 tokenizer (128{,}256 tokens):
61{,}440 optimizer steps with eight sequences per step
($\approx$32.2B tokens), a 1{,}024-step warm-up, peak learning rate
$10^{-3}$, and cosine decay to $10^{-4}$. This checkpoint's own frozen
full-depth execution is the LaCT baseline. The TTT-E2E backbone is the
released 1B checkpoint
\citep{tandon2025endtoendtesttimetraininglong}: 24 layers, hidden size
2{,}048, sliding-window attention of width 8{,}192, TTT mini-batch (chunk)
1{,}024, and fast weights in the MLPs of the last six layers. It is
pre-trained on DCLM-Baseline \citep{li2025datacomplmsearchgenerationtraining}
and long-context tuned on Books3, a component of the Pile
\citep{gao2020pile800gbdatasetdiverse}, both at 8{,}192-token context,
by its authors; we use it unchanged.

\paragraph{Router training.}
\papertabref{tab:app_hparams} lists the router and readout training settings.
We use the same long-context data source as each frozen backbone:
ProLong-64K for LaCT and Books3 for TTT-E2E, without task-specific or
evaluation-specific training data. Because each TTT-E2E training step takes
longer, we use 1{,}024 steps, compared with 2{,}048 for LaCT, while
preserving Stage~1 as the first $25\%$ of training.
For both, the warm-up equals Stage~1, so the learning rate peaks when hard
routing activates. The GTCF and two-stage ablations change one training
factor at a time. Fixed-depth controls train one rank-128 readout at a
single prefill depth under the same budget, restoring full depth for the
terminal chunk and answer processing; update-schedule controls
(no update and random 50\%) train no parameters.
The LaCT patch schedule processes approximately 4.29B token positions
($2{,}048\times32\times65{,}536$), including both stages; this counts
training exposure rather than unique tokens.
The efficiency proxy uses $(c_{\mathrm{pre}},c_{\mathrm{grp}})=(1,1)$ for
LaCT and $(18,4)$ for TTT-E2E. Only their ratio matters. These values
respectively represent a four-layer stem followed by equal-cost four-layer
routed groups, and an 18-layer ordinary prefix followed by two-layer TTT
groups. In the binary policy,
\textsc{Continue} always executes the complete group computation, including
fast-weight application and update; these are cost components of one
action, not additional router actions.

\begin{table}[h]
\caption{AdaWrite hyperparameters; both backbones remain frozen.
$^\dagger$Because the TTT-E2E pipeline is slower, it uses half as many
optimization steps while retaining the same Stage-1 fraction ($25\%$).}
\label{tab:app_hparams}
\begin{center}
\setlength{\tabcolsep}{1.8pt}
\begin{tabular}{@{}lcc@{}}
\toprule
& \textbf{LaCT 1B} & \textbf{TTT-E2E 1B}\\
\midrule
\multicolumn{3}{l}{\emph{Router}}\\
\quad Sites $K$ (exit depths $d_j$) & 5 at $\{4,8,12,16,20\}$ & 3 at $\{18,20,22\}$ (TTT suffix only)\\
\quad Actions per site & \multicolumn{2}{c}{\textsc{Exit} / \textsc{Continue}}\\
\quad Features & \multicolumn{2}{c}{mean and elementwise max pooling (concatenated)}\\
\quad Feature normalization & \multicolumn{2}{c}{\shortstack{separate RMSNorms for mean/max features\\at each site}}\\
\quad Head initialization & \multicolumn{2}{c}{\shortstack{weights $\mathcal{N}(0,0.02^2)$; bias $(-1,+1)$,\\toward \textsc{Continue}}}\\
\quad Temperature & \multicolumn{2}{c}{$1.0$ (fixed)}\\
\quad Decision rule & \multicolumn{2}{c}{\shortstack{deterministic argmax; straight-through gradients\\in training and TTT-E2E inner updates\\(TTT-E2E inference: \paperappref{app:e2e_inference})}}\\
\midrule
\multicolumn{3}{l}{\emph{Exit readouts}}\\
\quad Adapter rank $r$ & \multicolumn{2}{c}{\shortstack{128 (SiLU bottleneck,\\zero-initialized up-projection)}}\\
\quad Per-exit normalization & \multicolumn{2}{c}{\shortstack{RMSNorm; scale copied from the\\pretrained final norm}}\\
\quad Skipped-layer K/V & \multicolumn{2}{c}{computed from the detached exit boundary}\\
\quad Trainable parameters & 2.0M ($\approx0.18\%$) & 1.6M ($\approx0.16\%$)\\
\midrule
\multicolumn{3}{l}{\emph{Objective (\paperequationref{eq:total_objective})}}\\
\quad $\lambda_{\mathrm{exit}}$ / $\lambda_{\mathrm{eff}}$ / $\lambda_{z}$ & \multicolumn{2}{c}{$0.5$ / $0.5$ / $10^{-3}$}\\
\quad GTCF & \multicolumn{2}{c}{on (Stage 2 only)}\\
\midrule
\multicolumn{3}{l}{\emph{Data and sequence settings}}\\
\quad Frozen modules & \multicolumn{2}{c}{backbone, final normalization, LM head}\\
\quad Patch-training source & ProLong-64K & Books3 (the Pile)\\
\quad Sequence length & 65{,}536 & 8{,}192\\
\quad Chunk (TTT mini-batch) & 2{,}048 & 1{,}024\\
\quad Global batch (sequences) & \multicolumn{2}{c}{32}\\
\midrule
\multicolumn{3}{l}{\emph{Outer schedule and optimizer}}\\
\quad Total steps$^\dagger$ & 2{,}048 & 1{,}024\\
\quad Stage-1 (readout-only) steps & 512 & 256\\
\quad Stage-1 fraction of total & \multicolumn{2}{c}{$25\%$}\\
\quad Learning rate & \multicolumn{2}{c}{\shortstack{$10^{-3}$ peak $\to 10^{-4}$, cosine;\\linear warm-up $=$ Stage-1 length}}\\
\quad Optimizer & \multicolumn{2}{c}{\shortstack{AdamW, $\beta=(0.9,0.95)$, weight decay $0.1$;\\gradient clip $1.0$}}\\
\quad Seed & \multicolumn{2}{c}{42}\\
\bottomrule
\end{tabular}
\end{center}
\end{table}

\clearpage
\section{Prefill Efficiency and Measurement Protocol}\label{app:flops}

\subsection{Analytical FLOPs}
\papertabref{tab:lact_flops} reports GFLOPs per processed token for each
setting in \paperfigref{fig:flops}. We compute the ratios before rounding
these costs. We count $2mnk$ FLOPs for an
$m\times k$ by $k\times n$ matrix multiplication. For LaCT on S-NIAH-1 at 128K, the depth fraction
$8.2/24{=}0.34$ understates the analytical routed-to-full cost ratio of $0.45$, because the accounting
includes the LM head and the component costs of
attention, fast-weight reads, and updates. Each updating TTT-E2E chunk takes
one gradient step on its language-model loss. The backward pass traverses
the executed TTT suffix and frozen head, but computes parameter gradients
only for fast-weight matrices. We count the corresponding backward matrix
multiplications in addition to the forward computation (windowed
attention, all linear layers including
fast-weight reads, the LM head, router sites, exit readouts, and
substitute K/V computation in the routed model).

\paragraph{Accounting conventions.}
Costs are pooled over processed tokens, including the terminal chunk at full depth. PG-19 includes 65{,}536 context tokens and 256 teacher-forced continuation tokens per book; autoregressive generation is excluded. We charge the LM head at every processed token in both rows under a common convention, although some evaluations materialize fewer logits. Counts include router and exit-readout work retained by the implementation after a logical exit. Where aggregate routing records lack position information, attention costs use bounded estimates; the bound is at most $0.15\%$ of a TTT-E2E cell total. LaCT's substitute-K/V accounting on natural text is an upper bound with an effect of at most $0.75\%$ of the cell total. These are algorithmic FLOP estimates: kernel padding, rematerialization, replay, and small elementwise costs are excluded. The training-only teacher and ghost computations are outside this inference accounting.

\begin{table}[ht]
\caption{Analytical prefill FLOPs (GFLOPs per processed token) on the
samples of \papertabref{tab:lact_main}. Counts include forward computation
and native fast-weight updates (including LaCT's Muon optimizer); TTT-E2E
routes only its six-layer TTT suffix. Bold marks the lower cost within each
backbone.}
\label{tab:lact_flops}
\begin{center}
\setlength{\tabcolsep}{5pt}
\begin{tabular}{@{}lccccc@{}}
\toprule
& \multicolumn{3}{c}{S-NIAH-1} & LongBench~v2 & PG-19\\
\cmidrule(lr){2-4}
& 32K & 64K & 128K & &\\
\midrule
LaCT 1B (full) & 2.53 & 2.54 & 2.55 & 2.55 & 2.55\\
\;+ AdaWrite & \textbf{1.28} & \textbf{1.18}
& \textbf{1.15} & \textbf{2.43} & \textbf{2.40}\\
\midrule
TTT-E2E 1B (full) & 6.16 & 6.31 & 6.37 & 6.33 & 6.32\\
\;+ AdaWrite & \textbf{4.49} & \textbf{4.59}
& \textbf{4.65} & \textbf{6.21} & \textbf{5.60}\\
\bottomrule
\end{tabular}
\end{center}
\end{table}

\subsection{Measured Latency and Throughput}\label{app:prefill_timing}

We time full-depth LaCT and AdaWrite on the same inputs using RTX 6000 Ada
GPUs in BF16 with a batch size of one. For each input, we run six paired
trials across two GPU assignments, balancing which model runs first.
Each round starts with two warmup runs per model. We reset the fast-weight
state and K/V cache for each run and synchronize the GPU before and after
cached prefill. We exclude tokenization, data transfer, decoding, and task
scoring. On PG-19, we time only the 65{,}536 context tokens. The analytical
FLOP count also includes the 256 teacher-forced continuation tokens.

For each model, we take the median of the six timings for each input and
average these medians across inputs. We divide the mean latency of full-depth
LaCT by that of AdaWrite to obtain the speedup. Throughput is the total
number of input tokens divided by the sum of the per-input median times
in seconds. We compute 95\% confidence intervals for speedup by resampling
inputs with replacement, keeping the two models' measurements paired.

\papertabref{tab:prefill_timing_detail} compares measured speedups with the
FLOP ratios in \paperfigref{fig:flops}. On S-NIAH-1, the two agree closely
at 32K. At 64K and 128K, the measured speedups reach
$2.28\times$ and $2.37\times$, compared with FLOP ratios of $2.15\times$
and $2.21\times$. The overall speedup in \papertabref{tab:prefill_timing}
uses all six lengths, so longer inputs contribute more to the total time.

\begin{table}[ht]
\caption{Cached prefill on LaCT 1B at $\tau=0.50$. Each S-NIAH-1 length
has 100 inputs. The overall row pools all 600 inputs. The last column
gives the full-depth to routed FLOP ratios shown in \protect\paperfigref{fig:flops}.
A dash marks settings outside that figure.}
\label{tab:prefill_timing_detail}
\centering
\small
\setlength{\tabcolsep}{2pt}
\begin{tabular*}{\linewidth}{@{\extracolsep{\fill}}lrrrrrr@{}}
\toprule
& \multicolumn{2}{c}{Latency (ms)} & \multicolumn{2}{c}{Throughput (tokens/s)}
& Measured & FLOP \\
\cmidrule(lr){2-3}\cmidrule(lr){4-5}
Workload & LaCT & AdaWrite & LaCT & AdaWrite & speedup [95\% CI] & ratio \\
\midrule
S-NIAH-1 8K    &   229.74 &   176.69 & 34,289 & 44,582 & 1.300 [1.273, 1.329] & --- \\
S-NIAH-1 16K   &   511.27 &   291.86 & 30,664 & 53,716 & 1.752 [1.732, 1.773] & --- \\
S-NIAH-1 32K   & 1,107.57 &   556.35 & 29,323 & 58,377 & 1.991 [1.981, 2.001] & 1.98 \\
S-NIAH-1 64K   & 2,288.73 & 1,002.03 & 28,346 & 64,746 & 2.284 [2.277, 2.292] & 2.15 \\
S-NIAH-1 96K   & 3,498.55 & 1,505.19 & 27,977 & 65,027 & 2.324 [2.320, 2.329] & --- \\
S-NIAH-1 128K  & 4,812.51 & 2,030.68 & 27,195 & 64,450 & 2.370 [2.366, 2.374] & 2.21 \\
\midrule
S-NIAH-1 overall & 2,074.73 &   927.13 & 28,089 & 62,858 & 2.238 [2.235, 2.241] & --- \\
LongBench~v1   &   489.12 &   460.48 & 29,858 & 31,716 & 1.062 [1.053, 1.072] & --- \\
LongBench~v2   & 2,775.40 & 2,728.55 & 27,413 & 27,883 & 1.017 [1.011, 1.024] & 1.05 \\
PG-19          & 2,509.39 & 2,444.79 & 26,116 & 26,806 & 1.026 [1.013, 1.041] & 1.06 \\
\bottomrule
\end{tabular*}
\end{table}

\section{Detailed Experimental Results}\label{app:detailed}

\subsection{Boundary Guard and Threshold Sensitivity}\label{app:guard}

We use the same frozen LaCT checkpoint for all settings in
\papertabref{tab:guard_sweep}. We tune the inference threshold directly
on the 39 PG-19 books and 550 LongBench~v1 single-document QA examples
from \papershortsectionref{sec:exp_setup}. The guard keeps the last
updating chunk at full depth. All earlier updating chunks follow the
learned policy at the specified threshold.

\begin{table}[ht]
\caption{Boundary guard and exit threshold on LaCT 1B. Speedup is
full-depth LaCT latency divided by AdaWrite latency for cached prefill.
Cost is the fraction of full-depth prefill FLOPs used by each setting.
Brackets give paired 95\% bootstrap intervals for speedup
(\paperappref{app:prefill_timing}).}
\label{tab:guard_sweep}
\centering
\small
\setlength{\tabcolsep}{2pt}
\begin{tabular*}{\linewidth}{@{\extracolsep{\fill}}lcrrrrrr@{}}
\toprule
& & \multicolumn{3}{c}{PG-19} & \multicolumn{3}{c}{LongBench~v1} \\
\cmidrule(lr){3-5}\cmidrule(lr){6-8}
Setting & $\tau$ & PPL $\downarrow$ & Speedup [95\% CI] & Cost
& F1 (\%) $\uparrow$ & Speedup [95\% CI] & Cost \\
\midrule
LaCT (full) & ---  & 16.82 & \multicolumn{1}{c}{1.000} & 1.000 & 6.680 & \multicolumn{1}{c}{1.000} & 1.000 \\
AdaWrite    & 0.50 & 17.11 & 1.026 [1.013, 1.041] & 0.940 & 6.698 & 1.062 [1.053, 1.072] & 0.959 \\
\midrule
\;+ guard   & 0.50 & 16.80 & 1.024 [1.011, 1.039] & 0.943 & 6.750 & 1.054 [1.046, 1.063] & 0.963 \\
\;+ guard   & 0.48 & 16.83 & 1.139 [1.107, 1.171] & 0.860 & 6.787 & 1.142 [1.124, 1.163] & 0.891 \\
\;+ guard   & 0.47 & 16.86 & 1.249 [1.201, 1.301] & 0.796 & 6.775 & 1.191 [1.170, 1.214] & 0.857 \\
\;+ guard   & 0.46 & 16.90 & 1.458 [1.385, 1.539] & 0.704 & 6.639 & 1.288 [1.258, 1.320] & 0.800 \\
\;+ guard   & 0.45 & 17.03 & 1.727 [1.631, 1.833] & 0.616 & 6.758 & 1.463 [1.424, 1.504] & 0.722 \\
\bottomrule
\end{tabular*}
\end{table}

\paragraph{Exits next to the continuation.}
When the last PG-19 context chunk exits early, local attention in the
continuation reads substitute K/V for the skipped layers. At the default
threshold, this occurs in two books. On those books, perplexity is 24.60
for AdaWrite and 17.13 for LaCT. Lowering $\tau$ to 0.47 without the guard
causes the last context chunk to exit in 11 of 39 books. At this threshold,
keeping that chunk at full depth preserves its native K/V and lowers
perplexity across all books from 18.55 to 16.86.

\paragraph{Earlier exits on natural text.}
With the guard, lowering $\tau$ to 0.46 speeds up PG-19 prefill by
$1.46\times$ with perplexity within 0.5\% of full-depth LaCT. At $\tau=0.45$,
the speedup reaches $1.73\times$ and perplexity rises to 17.03.
On LongBench~v1, the same two thresholds give speedups of $1.29\times$
and $1.46\times$, with mean F1 of 6.64\% and 6.76\%, respectively.

\clearpage
\subsection{LaCT Controls and Retrieval Results by Context Length}

\begin{table}[h]
\caption{AdaWrite ablations and controls on LaCT 1B. GTCF off disables only the gate-teacher
counterfactual; joint (no two-stage) removes only the readout-only first stage under the same total budget; $z$-loss off sets $\lambda_z=0$ with everything else unchanged; fixed-depth models use prefill
depth 20 or 22 and train a rank-128 exit readout for the same
2{,}048 steps. The two TTT-update ablations keep the full 24-layer forward
path and use no router: no TTT update never updates the fast weights, and
random 50\% lets each TTT layer update on each chunk with a fair coin
(pattern fixed per sample). Reference rows repeat \papertabref{tab:lact_main};
S-NIAH-1 is averaged over six lengths. Per-length results appear in
\papertabref{tab:app_niah1}, \papertabref{tab:app_niah2}, and
\papertabref{tab:app_niah3} below.
Bold marks the better of full depth and AdaWrite; the last two rows are diagnostics rather than routing baselines.}
\label{tab:lact_ablation}
\begin{center}
\setlength{\tabcolsep}{3pt}
\begin{tabular}{@{}lcccccc@{}}
\toprule
& \multicolumn{2}{c}{S-NIAH-1 $\uparrow$}
& \multicolumn{2}{c}{LongBench~v2 $\uparrow$}
& \multicolumn{2}{c}{PG-19 ppl $\downarrow$}\\
\cmidrule(lr){2-3}\cmidrule(lr){4-5}\cmidrule(lr){6-7}
Model & Acc & D & Acc & D & Ppl & D\\
\midrule
LaCT 1B (full) & 0.73 & 24.0 & 0.260 & 24.0 & \textbf{16.82} & 24.0\\
\;+ AdaWrite & \textbf{0.81} & 9.7 & \textbf{0.272}
& 22.4 & 17.11 & 22.1\\
\midrule
\;+ GTCF off & 0.56 & 10.4 & 0.262 & 22.2 & 17.60 & 21.7\\
\;+ joint training & 0.56 & 14.8 & 0.264 & 23.7 & 17.27 & 23.7\\
\;+ $z$-loss off & 0.64 & 10.8 & 0.278 & 19.8 & 18.28 & 18.8\\
Fixed $d{=}22$ & 0.06 & 22.0 & 0.210 & 22.0 & 25.15 & 22.0\\
Fixed $d{=}20$ & 0.01 & 20.0 & 0.189 & 20.0 & 44.96 & 20.0\\
\midrule
No TTT updates & 0.08 & 24.0 & 0.308 & 24.0
& 20.64 & 24.0\\
Random 50\% updates & 0.55 & 24.0 & 0.305 & 24.0
& 16.93 & 24.0\\
\bottomrule
\end{tabular}
\end{center}
\end{table}

\papertabref{tab:app_niah1}, \papertabref{tab:app_niah2}, and
\papertabref{tab:app_niah3} report per-length accuracy
and average executed depth for the LaCT models of
\papershortsectionref{sec:experiments} and \papershortsectionref{sec:ablation} on RULER S-NIAH-1/2/3;
\papertabref{tab:app_e2e_niah} reports the same per-length breakdown for the
TTT-E2E~1B backbone. The corresponding LaCT ablation trends are visualized
in \paperfigref{fig:ablation_by_length} in the main paper. Depth averages
are the mean of the six
per-length depths, matching the convention of \papertabref{tab:lact_main}
and \papertabref{tab:lact_ablation}.

S-NIAH-1 is our primary retrieval analysis; S-NIAH-2/3 assess the same
policy relative to its frozen backbone on essay contexts. The original
LaCT study also reports low long-context accuracy on these tasks: its 760M
Muon model scores $7.8\%$ and $5.2\%$ at 32K (Table~7 of
\citealp{zhang2025test}). These published results provide context for the
task difficulty; our comparisons use our independently trained checkpoint.
The router learns through language modeling, so its decisions need not
track the distribution of evidence for a later retrieval question.

\begin{table}[t]
\caption{LaCT 1B: RULER S-NIAH-1 accuracy and average executed depth
by context length. ``D'' denotes average executed depth; model abbreviations
follow \papertabref{tab:lact_ablation}.}
\label{tab:app_niah1}
\begin{center}
\setlength{\tabcolsep}{4pt}
\begin{tabular}{@{}l*{6}{c}@{}}
\toprule
& \multicolumn{2}{c}{8K} & \multicolumn{2}{c}{16K} & \multicolumn{2}{c}{32K}
\\
\cmidrule(lr){2-3}\cmidrule(lr){4-5}\cmidrule(lr){6-7}
Model & Acc & D & Acc & D & Acc & D\\
\midrule
Full & 1.00 & 24.0 & 1.00 & 24.0 & 1.00 & 24.0\\
AdaWrite & 0.92 & 13.84 & 0.91 & 10.28 & 0.94 & 9.06\\
GTCF off & 0.86 & 15.36 & 0.83 & 11.72 & 0.78 & 9.83\\
Joint & 1.00 & 23.64 & 0.98 & 20.02 & 0.58 & 13.90\\
$z$-loss off & 0.94 & 17.04 & 0.93 & 12.16 & 0.84 & 9.96\\
Fixed $d{=}22$ & 0.20 & 22.0 & 0.10 & 22.0 & 0.02 & 22.0\\
Fixed $d{=}20$ & 0.03 & 20.0 & 0.01 & 20.0 & 0.00 & 20.0\\
No updates & 0.23 & 24.0 & 0.13 & 24.0 & 0.03 & 24.0\\
Random 50\% & 0.56 & 24.0 & 0.50 & 24.0 & 0.64 & 24.0\\
\bottomrule
\end{tabular}

\medskip
\begin{tabular}{@{}l*{8}{c}@{}}
\toprule
& \multicolumn{2}{c}{64K} & \multicolumn{2}{c}{96K}
& \multicolumn{2}{c}{128K} & \multicolumn{2}{c}{Avg}\\
\cmidrule(lr){2-3}\cmidrule(lr){4-5}\cmidrule(lr){6-7}\cmidrule(lr){8-9}
Model & Acc & D & Acc & D & Acc & D & Acc & D\\
\midrule
Full & 0.89 & 24.0 & 0.50 & 24.0 & 0.00 & 24.0 & 0.73 & 24.0\\
AdaWrite & 0.90 & 8.44 & 0.79 & 8.27 & 0.40 & 8.20 & 0.81 & 9.68\\
GTCF off & 0.64 & 8.83 & 0.19 & 8.47 & 0.07 & 8.32 & 0.56 & 10.42\\
Joint & 0.27 & 11.16 & 0.32 & 10.17 & 0.18 & 9.62 & 0.56 & 14.75\\
$z$-loss off & 0.74 & 8.88 & 0.30 & 8.55 & 0.11 & 8.35 & 0.64 & 10.82\\
Fixed $d{=}22$ & 0.03 & 22.0 & 0.00 & 22.0 & 0.00 & 22.0 & 0.06 & 22.0\\
Fixed $d{=}20$ & 0.00 & 20.0 & 0.00 & 20.0 & 0.00 & 20.0 & 0.01 & 20.0\\
No updates & 0.05 & 24.0 & 0.00 & 24.0 & 0.01 & 24.0 & 0.08 & 24.0\\
Random 50\% & 0.65 & 24.0 & 0.56 & 24.0 & 0.38 & 24.0 & 0.55 & 24.0\\
\bottomrule
\end{tabular}
\end{center}
\end{table}

\begin{table}[t]
\caption{LaCT 1B: RULER S-NIAH-2 accuracy and average executed depth
by context length. ``D'' denotes average executed depth; model abbreviations
follow \papertabref{tab:lact_ablation}.}
\label{tab:app_niah2}
\begin{center}
\setlength{\tabcolsep}{4pt}
\begin{tabular}{@{}l*{6}{c}@{}}
\toprule
& \multicolumn{2}{c}{8K} & \multicolumn{2}{c}{16K} & \multicolumn{2}{c}{32K}\\
\cmidrule(lr){2-3}\cmidrule(lr){4-5}\cmidrule(lr){6-7}
Model & Acc & D & Acc & D & Acc & D\\
\midrule
Full & 0.62 & 24.0 & 0.19 & 24.0 & 0.04 & 24.0\\
AdaWrite & 0.62 & 22.60 & 0.24 & 23.33 & 0.04 & 23.41\\
GTCF off & 0.64 & 22.71 & 0.19 & 24.00 & 0.04 & 22.36\\
Joint & 0.60 & 24.00 & 0.19 & 24.00 & 0.04 & 23.99\\
$z$-loss off & 0.46 & 17.38 & 0.17 & 18.34 & 0.04 & 17.66\\
Fixed $d{=}22$ & 0.14 & 22.0 & 0.07 & 22.0 & 0.02 & 22.0\\
Fixed $d{=}20$ & 0.00 & 20.0 & 0.00 & 20.0 & 0.00 & 20.0\\
No updates & 0.21 & 24.0 & 0.15 & 24.0 & 0.04 & 24.0\\
Random 50\% & 0.24 & 24.0 & 0.17 & 24.0 & 0.04 & 24.0\\
\bottomrule
\end{tabular}

\medskip
\begin{tabular}{@{}l*{8}{c}@{}}
\toprule
& \multicolumn{2}{c}{64K} & \multicolumn{2}{c}{96K}
& \multicolumn{2}{c}{128K} & \multicolumn{2}{c}{Avg}\\
\cmidrule(lr){2-3}\cmidrule(lr){4-5}\cmidrule(lr){6-7}\cmidrule(lr){8-9}
Model & Acc & D & Acc & D & Acc & D & Acc & D\\
\midrule
Full & 0.02 & 24.0 & 0.01 & 24.0 & 0.01 & 24.0 & 0.148 & 24.0\\
AdaWrite & 0.02 & 21.76 & 0.01 & 21.99 & 0.01 & 21.83 & 0.157 & 22.49\\
GTCF off & 0.02 & 21.39 & 0.01 & 22.10 & 0.01 & 22.25 & 0.152 & 22.47\\
Joint & 0.02 & 23.40 & 0.01 & 23.63 & 0.01 & 23.37 & 0.145 & 23.73\\
$z$-loss off & 0.02 & 17.16 & 0.01 & 17.43 & 0.01 & 17.21 & 0.118 & 17.53\\
Fixed $d{=}22$ & 0.01 & 22.0 & 0.01 & 22.0 & 0.00 & 22.0 & 0.042 & 22.0\\
Fixed $d{=}20$ & 0.00 & 20.0 & 0.00 & 20.0 & 0.00 & 20.0 & 0.000 & 20.0\\
No updates & 0.02 & 24.0 & 0.01 & 24.0 & 0.01 & 24.0 & 0.073 & 24.0\\
Random 50\% & 0.02 & 24.0 & 0.01 & 24.0 & 0.01 & 24.0 & 0.082 & 24.0\\
\bottomrule
\end{tabular}
\end{center}
\end{table}

\begin{table}[t]
\caption{LaCT 1B: RULER S-NIAH-3 accuracy and average executed depth
by context length. ``D'' denotes average executed depth; model abbreviations
follow \papertabref{tab:lact_ablation}.}
\label{tab:app_niah3}
\begin{center}
\setlength{\tabcolsep}{4pt}
\begin{tabular}{@{}l*{6}{c}@{}}
\toprule
& \multicolumn{2}{c}{8K} & \multicolumn{2}{c}{16K} & \multicolumn{2}{c}{32K}\\
\cmidrule(lr){2-3}\cmidrule(lr){4-5}\cmidrule(lr){6-7}
Model & Acc & D & Acc & D & Acc & D\\
\midrule
Full & 0.59 & 24.0 & 0.19 & 24.0 & 0.07 & 24.0\\
AdaWrite & 0.53 & 23.60 & 0.26 & 23.28 & 0.08 & 23.39\\
GTCF off & 0.58 & 24.00 & 0.19 & 24.00 & 0.08 & 22.28\\
Joint & 0.58 & 24.00 & 0.19 & 24.00 & 0.07 & 24.00\\
$z$-loss off & 0.41 & 17.24 & 0.08 & 18.57 & 0.07 & 18.06\\
Fixed $d{=}22$ & 0.16 & 22.0 & 0.03 & 22.0 & 0.01 & 22.0\\
Fixed $d{=}20$ & 0.01 & 20.0 & 0.00 & 20.0 & 0.00 & 20.0\\
No updates & 0.28 & 24.0 & 0.03 & 24.0 & 0.07 & 24.0\\
Random 50\% & 0.38 & 24.0 & 0.11 & 24.0 & 0.08 & 24.0\\
\bottomrule
\end{tabular}

\medskip
\begin{tabular}{@{}l*{8}{c}@{}}
\toprule
& \multicolumn{2}{c}{64K} & \multicolumn{2}{c}{96K}
& \multicolumn{2}{c}{128K} & \multicolumn{2}{c}{Avg}\\
\cmidrule(lr){2-3}\cmidrule(lr){4-5}\cmidrule(lr){6-7}\cmidrule(lr){8-9}
Model & Acc & D & Acc & D & Acc & D & Acc & D\\
\midrule
Full & 0.02 & 24.0 & 0.02 & 24.0 & 0.03 & 24.0 & 0.153 & 24.0\\
AdaWrite & 0.02 & 21.78 & 0.02 & 22.55 & 0.03 & 22.23 & 0.157 & 22.80\\
GTCF off & 0.02 & 21.06 & 0.02 & 22.14 & 0.03 & 22.32 & 0.153 & 22.63\\
Joint & 0.02 & 23.38 & 0.02 & 23.62 & 0.03 & 23.38 & 0.152 & 23.73\\
$z$-loss off & 0.02 & 17.30 & 0.02 & 17.61 & 0.03 & 17.36 & 0.105 & 17.69\\
Fixed $d{=}22$ & 0.01 & 22.0 & 0.01 & 22.0 & 0.02 & 22.0 & 0.040 & 22.0\\
Fixed $d{=}20$ & 0.00 & 20.0 & 0.00 & 20.0 & 0.00 & 20.0 & 0.002 & 20.0\\
No updates & 0.02 & 24.0 & 0.03 & 24.0 & 0.00 & 24.0 & 0.072 & 24.0\\
Random 50\% & 0.02 & 24.0 & 0.02 & 24.0 & 0.03 & 24.0 & 0.107 & 24.0\\
\bottomrule
\end{tabular}
\end{center}
\end{table}

\clearpage
\begin{table}[!t]
\caption{TTT-E2E 1B: RULER S-NIAH-1/2/3 accuracy and average executed depth
by context length. Routing is restricted to the six-layer TTT suffix,
giving an execution depth of 18--24 layers. The backbone's training context
is 8K, so longer contexts probe extrapolation. ``D''
denotes average executed depth.}
\label{tab:app_e2e_niah}
\begin{center}
\setlength{\tabcolsep}{4pt}
\begin{tabular}{@{}l*{6}{c}@{}}
\toprule
& \multicolumn{2}{c}{8K} & \multicolumn{2}{c}{16K} & \multicolumn{2}{c}{32K}\\
\cmidrule(lr){2-3}\cmidrule(lr){4-5}\cmidrule(lr){6-7}
Model & Acc & D & Acc & D & Acc & D\\
\midrule
\multicolumn{7}{l}{\emph{S-NIAH-1}}\\
Full & 1.00 & 24.0 & 0.47 & 24.0 & 0.17 & 24.0\\
AdaWrite & 1.00 & 20.46 & 0.48 & 20.26 & 0.16 & 20.04\\
\midrule
\multicolumn{7}{l}{\emph{S-NIAH-2}}\\
Full & 0.99 & 24.0 & 0.21 & 24.0 & 0.09 & 24.0\\
AdaWrite & 0.99 & 23.40 & 0.20 & 23.73 & 0.09 & 23.87\\
\midrule
\multicolumn{7}{l}{\emph{S-NIAH-3}}\\
Full & 0.77 & 24.0 & 0.15 & 24.0 & 0.08 & 24.0\\
AdaWrite & 0.75 & 23.37 & 0.15 & 23.72 & 0.08 & 23.87\\
\bottomrule
\end{tabular}

\medskip
\begin{tabular}{@{}l*{8}{c}@{}}
\toprule
& \multicolumn{2}{c}{64K} & \multicolumn{2}{c}{96K}
& \multicolumn{2}{c}{128K} & \multicolumn{2}{c}{Avg}\\
\cmidrule(lr){2-3}\cmidrule(lr){4-5}\cmidrule(lr){6-7}\cmidrule(lr){8-9}
Model & Acc & D & Acc & D & Acc & D & Acc & D\\
\midrule
\multicolumn{9}{l}{\emph{S-NIAH-1}}\\
Full & 0.14 & 24.0 & 0.08 & 24.0 & 0.06 & 24.0 & 0.32 & 24.0\\
AdaWrite & 0.14 & 20.04 & 0.08 & 20.00 & 0.06 & 20.08 & 0.32 & 20.15\\
\midrule
\multicolumn{9}{l}{\emph{S-NIAH-2}}\\
Full & 0.04 & 24.0 & 0.03 & 24.0 & 0.02 & 24.0 & 0.230 & 24.0\\
AdaWrite & 0.04 & 23.31 & 0.03 & 22.81 & 0.02 & 22.99 & 0.228 & 23.35\\
\midrule
\multicolumn{9}{l}{\emph{S-NIAH-3}}\\
Full & 0.08 & 24.0 & 0.07 & 24.0 & 0.10 & 24.0 & 0.208 & 24.0\\
AdaWrite & 0.08 & 23.31 & 0.07 & 22.80 & 0.09 & 22.98 & 0.203 & 23.34\\
\bottomrule
\end{tabular}
\end{center}
\end{table}

\section{Needle-Bearing Chunk Depth Analysis}\label{app:needle}

\paragraph{Protocol.}
For each of the same 100 S-NIAH-1 prompts per length, we map the needle
sentence to token positions and label every routed 2{,}048-token chunk
whose span overlaps it. The terminal prefill chunk is ineligible for
routing and excluded from both populations. Consequently, needles in that
chunk (2/5/1 samples at 32K/64K/128K) contribute no routed needle-bearing
chunk, while needles spanning a chunk boundary (1/0/1) label both chunks. The
instrumented rerun exactly reproduces archived routing and accuracy at 64K
and 128K. At 32K, one of 1{,}500 routed chunks changes from depth 8 to 24
across hardware, shifting mean depth by 0.01 and accuracy from 0.94 to
0.95 without affecting the conclusions.

\papertabref{tab:needle_summary} gives the chunk counts and mean depths
at each length used in \paperfigref{fig:needle_depth}.

\begin{table}[h]
\caption{Needle-bearing vs.\ other routed-chunk depth (AdaWrite on LaCT~1B,
S-NIAH-1; 100 samples per length). ``At 24'': share of needle-bearing
chunks reaching full depth; ``at 8'': share of other chunks exiting at the
second site.}
\label{tab:needle_summary}
\begin{center}
\begin{tabular}{lcccccc}
\toprule
& \multicolumn{3}{c}{Needle-bearing chunks} & \multicolumn{3}{c}{Other routed chunks}\\
\cmidrule(lr){2-4}\cmidrule(lr){5-7}
Length & $n$ & Depth & At 24 & $n$ & Depth & At 8\\
\midrule
32K & 99 & 23.03 & $94\%$ & 1{,}401 & 8.09 & $99.4\%$\\
64K & 95 & 22.32 & $89\%$ & 3{,}005 & 8.01 & $99.9\%$\\
128K & 100 & 20.20 & $76\%$ & 6{,}200 & 8.01 & $99.9\%$\\
\bottomrule
\end{tabular}
\end{center}
\end{table}

Across all three lengths, 254 of 268 full-depth routed chunks are
needle-bearing. All 14 remaining full-depth chunks immediately follow a
needle-bearing chunk, so deep routing remains localized to the needle
neighborhood. This analysis establishes where depth is allocated; it does
not by itself measure interference between fast-weight updates.

\section{Extended Ablation Discussion}\label{app:ablations}

\subsection{Training and Update Controls}

\paragraph{GTCF.}\phantomsection\label{app:ablation_gtcf}
Replacing the detached teacher with a continuation from the student's
routed state (\papershortsectionref{sec:approach_gtcf}) changes average depth
only modestly (10.4 vs.\ 9.7 layers), but lowers mean retrieval accuracy
from 0.81 to 0.56 (0.79 to 0.19 at 96K, 0.40 to 0.07 at 128K;
\paperfigref{fig:ablation_by_length}). PG-19 perplexity increases from
17.11 to 17.60. The retrieval gap is therefore not explained by a large
difference in average executed depth. This supports using an independent
full-depth comparator to train the gates.

\paragraph{Two-stage training.}\phantomsection\label{app:ablation_alignment}
With the same total training budget, training both the readouts and the
router from the first step reduces mean S-NIAH-1 accuracy from 0.81 to
0.56. The largest losses occur at 32K--128K
(0.94/0.90/0.79/0.40 $\to$ 0.58/0.27/0.32/0.18). Joint training also
increases mean depth from 9.7 to 14.8 layers. LongBench~v2 accuracy
and PG-19 perplexity change little (0.264 and 17.27, respectively).

\paragraph{Router $z$-loss.}\phantomsection\label{app:ablation_zloss}
Setting $\lambda_z=0$ and changing nothing else lowers S-NIAH-1 from 0.81 to
0.64 at a similar average depth (10.8 vs.\ 9.7 layers). The accuracy drop
occurs mainly beyond the training length (96K: 0.79 to 0.30; 128K: 0.40 to
0.11), while accuracy through 16K is unchanged or slightly higher. The router
also uses fewer layers on the other tasks: 18.8 layers on PG-19 (22.1 with the
$z$-loss), 19.8 on LongBench~v2 (22.4), and 17.5 to 17.7 on S-NIAH-2/3
(22.5 to 22.8), where accuracy drops to 0.118/0.105 from 0.157/0.157. PG-19
perplexity rises from 17.11 to 18.28, while LongBench~v2 changes from 0.272 to 0.278. We introduced the $z$-loss after observing gradient-norm spikes during router training. The ablation also shows its practical value for long-context retrieval and PG-19 continuation prediction.

\paragraph{Fixed-depth exit.}\phantomsection\label{app:ablation_fixed}
We fix prefill depth at 20 or 22, keeping the rank-128 readout and training
budget unchanged. The terminal chunk and answer tokens still run at full
depth. Despite using more layers than AdaWrite on S-NIAH-1, the two
controls score only 0.01 and 0.06, respectively. Both fall below chance
(0.25) on LongBench~v2. PG-19 perplexity rises to 44.96 at depth 20
and 25.15 at depth 22.

\paragraph{Update schedules.}\phantomsection\label{app:ablation_updates}
Both controls in the last two rows of \papertabref{tab:lact_ablation}
run all 24 layers without a router. Disabling updates lowers mean S-NIAH-1
accuracy from 0.73 to 0.08 and raises PG-19 perplexity from 16.82 to 20.64.
Random thinning retains each layer's update independently with probability
0.5 and gives a perplexity of 16.93. It improves retrieval over full
updating at 96K (0.56 vs.\ 0.50) and 128K (0.38 vs.\ 0.00), but lowers
accuracy at 32K from 1.00 to 0.64. AdaWrite reaches 0.79 at 96K and
0.40 at 128K while executing fewer layers.

\subsection{Write Placement and Execution Depth}\label{app:write_placement}

\paragraph{Depth shuffling.}
For each of 600 S-NIAH-1 inputs, we randomly permute AdaWrite's recorded
depths among its updating chunks. The terminal chunk stays at full depth.
Each permutation preserves the depth distribution and the number of updates
at every layer. At 96K, shuffling lowers accuracy from 79\% to 2.6\%
(\papertabref{tab:write_placement}).

\begin{table}[ht]
\caption{S-NIAH-1 accuracy (\%) on LaCT 1B, with 100 inputs per length.
We average five shuffles per input. Write-only replays AdaWrite's
recorded write decisions at full depth.}
\label{tab:write_placement}
\centering
\setlength{\tabcolsep}{3pt}
\begin{tabular*}{\linewidth}{@{\extracolsep{\fill}}lrrrrr@{}}
\toprule
Length & LaCT & AdaWrite & Random 50\% & Depth shuffle & Write-only \\
\midrule
8K    & 100 & 92 & 56 & 76.4 & 92 \\
16K   & 100 & 91 & 50 & 39.0 & 91 \\
32K   & 100 & 94 & 64 & 14.0 & 93 \\
64K   &  89 & 90 & 65 &  8.0 & 89 \\
96K   &  50 & 79 & 56 &  2.6 & 78 \\
128K  &   0 & 40 & 38 &  1.8 & 41 \\
\midrule
Mean  & 73.17 & 81.00 & 54.83 & 23.63 & 80.67 \\
\bottomrule
\end{tabular*}
\end{table}

\paragraph{Write-only routing.}
We run all 24 layers with native attention K/V and fast-weight reads.
The first exit decision stops further writes for that chunk, leaving
the fast weights and momentum of all deeper layers unchanged.
\emph{Replay} uses AdaWrite's recorded write schedule. \emph{Online}
recomputes routing decisions during the full forward pass. Both use the
same checkpoint without retraining.

\begin{table}[ht]
\caption{Write-only routing on LaCT 1B. Accuracy averages six lengths for
S-NIAH-1 and 17 subtasks for LongBench~v2. Cost is the fraction of
full-depth prefill FLOPs used on the same inputs.}
\label{tab:write_only}
\centering
\small
\setlength{\tabcolsep}{2pt}
\begin{tabular*}{\linewidth}{@{\extracolsep{\fill}}lrrrrrrr@{}}
\toprule
& \multicolumn{2}{c}{Accuracy (\%)} & PG-19 & \multicolumn{3}{c}{S-NIAH-1 cost} & PG-19 \\
\cmidrule(lr){2-3}\cmidrule(lr){5-7}
Setting & S-NIAH-1 & LongBench~v2 & PPL & 32K & 64K & 128K & cost \\
\midrule
LaCT (full)        & 73.17 & 25.95 & 16.82 & 1.000 & 1.000 & 1.000 & 1.000 \\
AdaWrite           & 81.00 & 27.19 & 17.11 & 0.506 & 0.466 & 0.452 & 0.940 \\
Write-only replay  & 80.67 & 29.45 & 16.79 & 0.911 & 0.898 & 0.896 & 0.988 \\
Write-only online  & 80.67 & 29.19 & 16.79 & 0.911 & 0.898 & 0.896 & 0.988 \\
\bottomrule
\end{tabular*}
\end{table}

Replay stays within one percentage point of AdaWrite at every length
(\papertabref{tab:write_placement}). Both controls retain nearly all of
AdaWrite's mean retrieval gain over LaCT (\papertabref{tab:write_only}).

Early exit accounts for most of the computational savings. At 128K,
it nearly halves analytical prefill FLOPs relative to replay with the
same write schedule.

At 8K, 16K, and 32K, every error in the write-only comparison occurred
when the router stopped writes early on a needle-bearing chunk. Even with
all 24 layers running, replay trails LaCT by 7 to 9 percentage points.

\subsection{Answer Choices on LongBench~v2}\label{app:label_diagnostic}

With updates disabled or randomly thinned, LaCT scores higher than
AdaWrite on LongBench~v2 (\papertabref{tab:lact_ablation}). Both controls
favor option C. Always choosing C comes within one percentage point of
both controls in macro accuracy (\papertabref{tab:label_diagnostic}).
The higher scores offer little evidence of better document use.

\begin{table}[ht]
\caption{LongBench~v2 results on 358 questions. Macro accuracy weights the
17 subtasks equally, so the ranking can differ from that by total correct
answers. Dashes indicate unreported counts.}
\label{tab:label_diagnostic}
\centering
\setlength{\tabcolsep}{3pt}
\begin{tabular*}{\linewidth}{@{\extracolsep{\fill}}lrrrrr@{}}
\toprule
& LaCT & AdaWrite & No updates & Random 50\% & Always C \\
\midrule
Macro accuracy (\%) & 25.95 & 27.19 & 30.84 & 30.46 & 29.85 \\
Chose C & --- & --- & 320 & 272 & 358 \\
Correct answers & --- & --- & 110 & 113 & 112 \\
\bottomrule
\end{tabular*}
\end{table}

\section{Routing Scope on TTT-E2E: Stateful Suffix versus Whole Network}
\label{app:scope}

The main-text TTT-E2E model routes its stateful suffix at depths
$\{18,20,22\}$; exits skip two, four, or six TTT layers. We compare this with
whole-network routing using LaCT's five sites at depths
$\{4,8,12,16,20\}$. Its first four sites precede the TTT suffix, so exits at
depth 16 or earlier skip the entire suffix and remaining ordinary
Transformer layers. Both variants use the same
released 1B checkpoint, Books3 patch training, 1{,}024 steps with the same
Stage~1 fraction, GTCF, $\lambda_{\mathrm{eff}}=0.5$, $\lambda_z=10^{-3}$,
rank-128 readouts, and the evaluation protocol of
\papershortsectionref{sec:exp_setup}. \papertabref{tab:scope} reports quality
and average execution depth; \papertabref{tab:scope_sites} reports, for each
site, the fraction of chunks reaching it that exit there.

\begin{table}[h]
\caption{Routing scope for AdaWrite on TTT-E2E 1B. ``D'': average executed depth
over eligible prefill chunks (24 layers total). The TTT-suffix model is used in
\papertabref{tab:lact_main}; whole-network routing uses sites
$\{4,8,12,16,20\}$ with otherwise identical training. Bold compares routed
models; the full-depth baseline is shared. S-NIAH-1 averages six lengths.}
\label{tab:scope}
\begin{center}
\setlength{\tabcolsep}{3pt}
\begin{tabular}{@{}lcccccc@{}}
\toprule
& \multicolumn{2}{c}{S-NIAH-1 $\uparrow$}
& \multicolumn{2}{c}{LongBench~v2 $\uparrow$}
& \multicolumn{2}{c}{PG-19 ppl $\downarrow$}\\
\cmidrule(lr){2-3}\cmidrule(lr){4-5}\cmidrule(lr){6-7}
Model & Acc & D & Acc & D & Ppl & D\\
\midrule
TTT-E2E 1B (full) & 0.32 & 24.0 & 0.249 & 24.0 & 11.84 & 24.0\\
\;+ AdaWrite (TTT suffix) & \textbf{0.32} & 20.1 & 0.237 & 23.7 & \textbf{12.24} & 22.4\\
\;+ AdaWrite (whole network) & 0.30 & 24.0 & \textbf{0.245} & 20.5 & 12.69 & 19.6\\
\bottomrule
\end{tabular}
\end{center}
\end{table}

\begin{table}[h]
\caption{Per-site exit rates for AdaWrite on TTT-E2E 1B, pooled over eligible
chunks and conditioned on reaching each site. Chunks that exit are excluded from later sites. Both layouts list
site depths.}
\label{tab:scope_sites}
\begin{center}
\setlength{\tabcolsep}{4pt}
\begin{tabular}{@{}llccccc@{}}
\toprule
Scope & Task & \multicolumn{5}{c}{Exit rate at site (\%)}\\
\midrule
TTT suffix only & site depth & 18 & 20 & 22 & &\\
& S-NIAH-1 & 0.0 & 98.5 & 0.0 & &\\
& LongBench~v2 & 1.7 & 3.5 & 1.9 & &\\
& PG-19 & 2.6 & 37.9 & 0.3 & &\\
\midrule
Whole network & site depth & 4 & 8 & 12 & 16 & 20\\
& S-NIAH-1 & 0.1 & 0.0 & 0.0 & 0.0 & 0.0\\
& LongBench~v2 & 8.2 & 12.1 & 0.2 & 0.2 & 1.3\\
& PG-19 & 12.1 & 11.7 & 0.1 & 1.5 & 7.8\\
\bottomrule
\end{tabular}
\end{center}
\end{table}

\paragraph{Where the two routers exit.}
The two layouts allocate depth differently. Suffix routing reduces depth mainly on S-NIAH-1: 98.5\% of chunks reaching depth 20 exit there, so most chunks update the first two of the six stateful layers. On natural text it stays deeper, averaging 23.7 layers on LongBench~v2 and 22.4 on PG-19. Whole-network routing almost never exits on S-NIAH-1 (24.0 layers after rounding), but stops after four or eight layers on roughly one fifth of natural-text chunks. The rates in \papertabref{tab:scope_sites} are conditional on reaching each site; combining the first two gives approximately 19\% of LongBench~v2 chunks and 22\% of PG-19 chunks. These shallow exits omit both ordinary Transformer layers and the entire TTT suffix.

\paragraph{Quality and depth.}
Whole-network routing gives lower retrieval accuracy: S-NIAH-1 falls to 0.92 from 1.00 at 8K and averages 0.30 instead of 0.32; S-NIAH-2/3 fall to 0.203/0.165 from 0.228/0.203. PG-19 perplexity is 12.69, compared with 12.24 for suffix routing and 11.84 for the full-depth baseline. Whole-network routing gives slightly higher LongBench~v2 accuracy (0.245 vs.\ 0.237). Allowing shallower exits therefore reduces depth on natural text, with different effects on task performance. Suffix routing retains the ordinary Transformer prefix and selects write depth in increments of two stateful layers.

\paragraph{Why route the stateful suffix.}
Suffix routing saves deep writes on S-NIAH-1, whereas whole-network
routing remains near full depth. This supports routing around fast-weight
layers (\papershortsectionref{sec:approach_router}), where each decision
controls memory transitions. Adaptive computation in the ordinary
Transformer prefix remains a separate direction.

\end{document}